\documentclass[aps,prx,reprint,groupedaddress,amsmath,amssymb,longbibliography]{revtex4-2}
\usepackage{graphicx}
\usepackage{bm}
\usepackage{hyperref}
\hypersetup{
    colorlinks=true,
    citecolor=blue,
    linkcolor=blue,
    urlcolor=blue
}
\begin{document}

\title{Generalization through Bayesian Prediction in Diffusion Models}
\author{Tomoei Takahashi}
\email{takahashi.tomoei@shizuoka.ac.jp}
\affiliation{Department of Mathematical and Systems Engineering, Shizuoka University,
3-5-1 Johoku, Chuo-ku, Hamamatsu 432-8561, Japan}
\date\today

\begin{abstract}
Why diffusion models generalize from limited data is an intriguing and fundamental question in machine learning and in the statistical mechanical analysis of generative models.
Recent analyses have identified conditions that
favor generalization, including early stopping
and low model complexity.
Yet the underlying mechanism remains unclear.
We propose that by implicitly learning the Bayesian
predictive distribution, diffusion models can
approach the true distribution even with relatively
few training examples.
We recast diffusion models in a Bayesian framework
and use the replica method to derive the Bayes
generalization loss analytically.
Our calculation accounts for correlations between
all pairs of time steps in the reverse diffusion
process.
We compare the model distribution, the Bayesian
predictive distribution at the temperature that
minimizes this loss, and the true distribution.
We measure their pairwise distances using the root
mean square of one-dimensional 2-Wasserstein
distances along the principal axes of the training
data.
This measure satisfies the triangle inequality.
During training, the model distribution approaches
the Bayesian predictive distribution more rapidly
than it approaches the true distribution.
By closely approximating the predictive distribution,
the model ultimately approaches the true distribution
as well and thus generalizes.
These findings suggest that learning the score field
of the training data at multiple noise levels in
a single run implicitly captures information about
fluctuations across repeated training runs and
thereby contributes to generalization.
\end{abstract}

\maketitle

\section{Introduction}
\label{sec:intro}

Diffusion models underpin many state-of-the-art generative AI systems capable of producing high-quality images, videos, and audio
~\cite{SohlDickstein2015,Ho2020,Ho2022Video,Kong2021}.
A striking feature of these models is their ability to produce samples that share the statistical properties of the training data yet are absent from the training set. The scale of the problem makes this capacity for generalization particularly puzzling. In high dimensions, the number of samples needed to learn a distribution can grow exponentially with dimension. Statistical mechanical analyses of diffusion models with continuous~\cite{Biroli2024} and discrete~\cite{TakahashiDiscrete2026} variables have identified regimes in which avoiding collapse onto individual training samples requires just such exponential growth.

In practice, diffusion models appear to evade this curse of dimensionality. CIFAR-10, for example, contains only $50\,000$ training images, each with $3072$ components~\cite{Krizhevsky2009}. How does a model trained on so few examples generate new images that retain the characteristic features of the data? The question may also bear on generalization in large language models, given the connection between diffusion and the ability of transformers to implement denoising steps in context~\cite{Rosu2025}.

Much of the theory of diffusion models addresses the boundary between generalization and memorization. Longer training and greater model capacity can both favor memorization~\cite{Biroli2024,Li2023,Achilli2025,Bonnaire2025,George2026,Urfin2026,Ye2026}. In particular, Bonnaire \textit{et al.}~\cite{Bonnaire2025} identified two time scales in training. The model first learns to generalize and later begins to memorize, with an intervening time window that grows in proportion to the training set size. Increasing the number of parameters in the score network can likewise drive a model from generalization to overfitting~\cite{George2026,Urfin2026,Farghly2026}. These results identify conditions under which a diffusion model can avoid memorization.

Complementary approaches give a physical picture of how novel samples arise. In an associative memory description, increasing the number of training samples gives rise to spurious states alongside the attractors associated with individual examples. These additional states have no direct counterparts in the training set and help characterize the transition from memorization to generalization~\cite{Pham2026}. Another approach constructs models in which each score estimate has access to only part of the noisy input. For example, estimating the score at each pixel from a surrounding patch allows the model to combine local patterns drawn from different training images. This mechanism gives rise to a form of combinatorial creativity~\cite{Kamb2025,Hunt2026}.

The ability to produce novel samples does not by itself explain how a model recovers the statistics of the underlying distribution. Several different restrictions on the information available to the model may also be consistent with the same experiments. It remains unclear whether trained networks in fact rely only on local information. This leaves open a central question about generalization. What brings the distribution generated by a trained model close to the distribution from which its training data were drawn?

One difficulty is deciding which part of a diffusion model to analyze. A single neural network typically learns to approximate the score by solving a family of coupled denoising score matching problems at different noise levels~\cite{Hyvarinen2005,Vincent2011,Song2019}. Generation adds a second difficulty. The likelihood of a single output involves an integral over an entire reverse trajectory. This makes it hard to construct and evaluate a quantity, analogous to a free energy, that characterizes the combined effect of training and generation.

We view this process as Bayesian learning and prediction. A Bayesian prediction averages the likelihood of a new observation over a posterior distribution of parameters conditioned on the training data. This suggests a concrete hypothesis for diffusion models. The distribution generated after a single training run may already reflect fluctuations across many possible parameter values. To examine this possibility, we use the replica method to calculate the Bayes generalization loss, a measure of the predictive distribution's performance on unseen data. We then compare the resulting prediction with the distribution generated along a single training trajectory.

\section{Bayesian framework}
\label{sec:bayes}

\subsection{Bayesian learning and prediction}
\label{sec:bayes1}

Bayesian inference distinguishes learning from prediction. The posterior distribution describes what the observations tell us about the model parameters. The Bayesian predictive distribution (hereafter referred to as the predictive distribution) uses that information to predict the next observation.

Let $\mathcal D$ denote the training set, $\theta$ the model parameters, and $\hat{\bm x}$ a new observation to be predicted. By Bayes' theorem, the posterior is
\begin{equation}
    P_{\mathrm{pos}}(\theta\mid\mathcal D)
    =\frac{P(\mathcal D\mid\theta)\pi(\theta)}
    {\int d\theta\,P(\mathcal D\mid\theta)\pi(\theta)}.
    \label{eq def Bayes theorem}
\end{equation}
Here $P(\bm x\mid\theta)$ is the likelihood and $\pi(\theta)$ is the prior distribution over the parameters. Averaging the likelihood of $\hat{\bm x}$ over the posterior gives the predictive distribution,
\begin{equation}
    P_{\mathrm{pred}}(\hat{\bm x}\mid\mathcal D)
    =\int d\theta\,P(\hat{\bm x}\mid\theta)P_{\mathrm{pos}}(\theta\mid\mathcal D).
    \label{eq def prediction dist}
\end{equation}

Following Watanabe's theory of Bayesian learning~\cite{Watanabe2010}, we quantify predictive performance by the \emph{Bayes generalization loss}. For a given training set $\mathcal D$, this is the expected negative log predictive density of a new observation drawn from the true distribution $q$,
\begin{equation}
    G(\mathcal D)=-\int d\hat{\bm x}\,q(\hat{\bm x})
    \log P_{\mathrm{pred}}(\hat{\bm x}\mid\mathcal D).
    \label{eq def bayes generalization error}
\end{equation}
To see what this loss measures, we add and subtract the Shannon entropy
\[
    H[q(\hat{\bm x})]=-\int d\hat{\bm x}\,q(\hat{\bm x})\log q(\hat{\bm x})
\]
in Eq.~\eqref{eq def bayes generalization error}. This gives
\begin{equation}
    G(\mathcal D)=D_{\mathrm{KL}}(q\mid\mid P_{\mathrm{pred}})
    +H[q(\hat{\bm x})],
    \label{eq G meaning calc 2}
\end{equation}
where
\[
    D_{\mathrm{KL}}(Q\mid\mid P)=\int d\bm x\,Q(\bm x)
    \log\frac{Q(\bm x)}{P(\bm x)}
\]
is the Kullback--Leibler (KL) divergence between distributions $Q$ and $P$. Since the entropy of $q$ is fixed, minimizing the Bayes generalization loss is equivalent to minimizing the KL divergence from the true distribution to the predictive distribution.

\subsection{Generalized Bayesian inference under model misspecification}
\label{sec:bayes2}

Applying this framework to a diffusion model poses an immediate difficulty. For high-dimensional data such as images or audio, it is rarely clear how to specify a likelihood $P(\mathcal D\mid\theta)$ for the process that produced the training set.

Generalized Bayesian inference allows us to update a prior using a loss function in place of a negative log likelihood~\cite{Bissiri2016}. Given a loss function $\mathcal L(\theta,\mathcal D)$ and an inverse temperature $\beta$, we take the reference measure to be $d\theta$ and write the posterior as
\begin{equation}
    P_{\mathrm{pos}}(\theta\mid\mathcal D)
    =\frac{e^{-\beta\mathcal L(\theta,\mathcal D)}}
    {\mathcal Z_\beta(\mathcal D)},
    \label{eq def Gibbs posterior}
\end{equation}
where $\mathcal Z_\beta(\mathcal D)=\int d\theta\,e^{-\beta\mathcal L(\theta,\mathcal D)}$ is the normalization constant. This distribution is known as the Gibbs posterior. The choice $\beta=1$ recovers the usual Bayesian update when the loss is the negative log likelihood.

The posterior alone does not specify how to predict new observations, and choosing a likelihood for prediction can require strong assumptions. In the context of time series forecasting, Loaiza-Maya \emph{et al.}~\cite{LoaizaMaya2021} proposed a way to link learning directly to prediction. Let $P_\theta^t$ be a model that uses the information available at time $t$ to predict the observation at time $t+1$. Once $y_{t+1}$ is observed, the forecast receives a score $S(P_\theta^t,y_{t+1})$. The cumulative score through time $n$ is
\begin{equation}
    S_n(P_\theta^{1:n})=\sum_{t=0}^{n-1}S(P_\theta^t,y_{t+1}).
\end{equation}
Writing $\mathcal F_n$ for all information available through time $n$, we denote the predictive model for a future observation $\hat y$ by
\begin{equation}
    P_\theta^{1:n}=P(\hat y\mid\theta,\mathcal F_n).
\end{equation}
With a prior $\Pi(\theta)$, the proposed update gives the posterior
\begin{equation}
    P_{\mathrm{pos}}(\theta\mid\bm y_{1:n})
    =\frac{e^{wS_n(P_\theta^{1:n})}\Pi(\theta)}
    {\int d\theta\,e^{wS_n(P_\theta^{1:n})}\Pi(\theta)},
\end{equation}
where $\bm y_{1:n}$ comprises all observations through time $n$ and $w$ controls the weight assigned to the score. The predictive distribution is then
\begin{equation}
    P_{\mathrm{pred}}(\hat y\mid\bm y_{1:n})
    =\int d\theta\,P(\hat y\mid\theta,\mathcal F_n)
    P_{\mathrm{pos}}(\theta\mid\bm y_{1:n}).
\end{equation}
Loaiza-Maya \emph{et al.} suggested that this approach could apply more broadly to machine learning. It has since been used in variational inference for high-dimensional data~\cite{Frazier2025}.

\subsection{Generalized Bayesian inference for diffusion models}
\label{sec:bayes3}

To see how diffusion models fit into this framework, we first review how they learn and generate data. We focus on the denoising diffusion probabilistic model (DDPM)~\cite{Ho2020}, which underlies much of modern diffusion-based generation.

A DDPM learns a sequence of vector fields that drive samples from a standard Gaussian distribution $P_L=\mathcal N(\bm 0,\bm I)$ toward the empirical distribution $P_{\mathrm{data}}$ of the training set.\footnote{We reserve $T$ for temperature. For the number of diffusion steps, usually denoted by $T$ in DDPMs, we use $L$ by analogy with the depth of a neural network.}
The resulting model distribution reflects the features of the training data. Throughout, $\mathcal N(\bm\mu,\bm\Sigma)$ denotes a multivariate Gaussian with mean $\bm\mu$ and covariance $\bm\Sigma$, and $\bm I$ denotes the identity matrix.

The vector fields are gradients of the log densities of intermediate distributions. To construct these distributions, we start from $\bm x_0\sim P_{\mathrm{data}}$ and add progressively stronger Gaussian noise, approaching $P_L$. In a DDPM this forward diffusion is a Markov process,
\begin{align}
    Q(\bm x_{1:L}\mid\bm x_0)
    &=\prod_{t=1}^L Q(\bm x_t\mid\bm x_{t-1}),\\
    Q(\bm x_t\mid\bm x_{t-1})
    &=\mathcal N\bigl(\sqrt{\alpha_t}\bm x_{t-1},
    (1-\alpha_t)\bm I\bigr).
\end{align}
A typical noise schedule satisfies $0<1-\alpha_1<1-\alpha_2<\cdots<1-\alpha_L<1$.

Reverse diffusion transports samples from $P_L$ toward $P_{\mathrm{data}}$ by a second Markov process,
\begin{equation}
    P_\theta(\bm x_{0:L})=P_L(\bm x_L)
    \prod_{t=1}^L P_\theta(\bm x_{t-1}\mid\bm x_t),
    \label{eq def reverse process}
\end{equation}
\begin{multline}
    P_\theta(\bm x_{t-1}\mid\bm x_t)\\
    =\mathcal N\bigl(\bm\mu_\theta(\bm s_\theta(\bm x_t,t)),
    \bm\Sigma_\theta(\bm s_\theta(\bm x_t,t))\bigr).
    \label{eq def reverse process each time}
\end{multline}
Here $\bm s_\theta(\bm x_t,t)$ is a model of the score function with parameters $\theta$. The score is the gradient of the log density with respect to the data,
\begin{equation}
    \bm s(\bm x)=\nabla_{\bm x}\log P(\bm x),
\end{equation}
where the subscript on $\nabla$ specifies the differentiation variable. At each time $t$, the model approximates the score $\bm s(\bm x_t,t)=\nabla_{\bm x_t}\log Q_t(\bm x_t)$ of the forward marginal $Q_t$. Equations~\eqref{eq def reverse process} and~\eqref{eq def reverse process each time} use these learned fields to guide samples back toward the target. We refer to the two Markov processes as the forward and reverse processes.

The marginal at time zero, the endpoint of the reverse process, is the \emph{model distribution}
\begin{multline}
    P_0(\bm x_0\mid\theta)=\int\Biggl(\prod_{t=1}^L d\bm x_t\Biggr)\\
    \times\Biggl(\prod_{t=1}^L P_\theta(\bm x_{t-1}\mid\bm x_t)\Biggr)
    P_L(\bm x_L).
    \label{eq def gen likelihood}
\end{multline}
Conditioning on $\theta$ makes the dependence on the learned parameters explicit. The DDPM training objective bounds $-\log P_0(\bm x_0\mid\theta)$ from above. In terms of the evidence lower bound (ELBO), a functional satisfying $\mathrm{ELBO}[P(\bm x)]\leq\log P(\bm x)$, the objective is
\begin{equation}
    \mathcal L(\theta)=-\mathrm{ELBO}[P_0(\bm x_0\mid\theta)].
\end{equation}
Following Ref.~\cite{Ho2020}, we use the simplified loss obtained by dropping the time-dependent weights and terms independent of $\theta$. With $\bar\alpha_t=\prod_{s=1}^t\alpha_s$, it reads
\begin{equation}
    \mathcal L(\theta)=\sum_{t=1}^L
    \mathbb E_{\mathrm{data},\bm\xi}
    \bigl[\|\sqrt{1-\bar\alpha_t}\,\bm s_\theta(\bm x_t,t)
    +\bm\xi\|_2^2\bigr].
    \label{eq def DDPM loss func main text}
\end{equation}
The expectation is over $\bm x_0\sim P_{\mathrm{data}}$ and $\bm\xi\sim\mathcal N(\bm 0,\bm I)$.

We propose to identify the predictive model and cumulative score of Sec.~\ref{sec:bayes2} with the model distribution and the negative training loss, respectively,
\begin{align}
    P_\theta^{1:n}&=P_0(\bm x_0\mid\theta),
    \label{eq corresp prediction model}\\
    S_n(P_\theta^{1:n})&=-\mathcal L(\theta).
\end{align}
The key step is Eq.~\eqref{eq corresp prediction model}. The distribution at the end of the reverse process, which incorporates the full sequence of learned score fields, serves as the model for predicting an unseen observation. To our knowledge, this is the first application of the predictive framework of Loaiza-Maya \emph{et al.}~\cite{LoaizaMaya2021} to diffusion models.

For a training set $\mathcal D$, generalized Bayesian inference now gives the posterior and the predictive distribution,
\begin{align}
    P_{\mathrm{pos}}(\theta\mid\mathcal D)
    &=\frac{e^{-\beta\mathcal L(\theta)}}
    {\int d\theta\,e^{-\beta\mathcal L(\theta)}},
    \label{eq def posterior in this framework}\\
    P_{\mathrm{pred}}(\bm x_0\mid\mathcal D)
    &=\int d\theta\,P_0(\bm x_0\mid\theta)
    P_{\mathrm{pos}}(\theta\mid\mathcal D).
    \label{eq def Ppred in this framework}
\end{align}
We evaluate the resulting predictions using the Bayes generalization loss in Eq.~\eqref{eq def bayes generalization error}.

In ordinary use, a diffusion model generates samples with the parameters learned in a single training run. To study how such a model generalizes, we compare it with a hypothetical model that samples from the predictive distribution. This construction lets us ask how much of the effect of parameter fluctuations survives in the output of a single model.

\section{Model and replica analysis}
\label{sec:model}

\subsection{The linear diffusion model}
\label{sec:model1}

A known target distribution lets us evaluate generalization directly. We choose a simple benchmark in $N$ dimensions,
\begin{equation}
    q(\bm x_0)=\mathcal N(\bm 0,\sigma_0^2\bm I),
    \qquad \sigma_0^2\ne 1.
    \label{eq def true dist main text}
\end{equation}
The restriction on the variance ensures that the target differs from the standard Gaussian at the start of the reverse process.

To give the model the capacity to recover the target, we use the form of the true score at each noise level to guide our choice of parametrization. For the Gaussian target, the forward marginals are
\[
    Q_t(\bm x_t)=\int d\bm x_0\,
    Q(\bm x_t\mid\bm x_0)q(\bm x_0).
\]
Iterating the Gaussian transitions gives
$Q(\bm x_t\mid\bm x_0)=\mathcal N(\sqrt{\bar\alpha_t}\bm x_0,
(1-\bar\alpha_t)\bm I)$, so that
\begin{multline}
    Q_t(\bm x_t)=\bigl(2\pi[1+(\sigma_0^2-1)\bar\alpha_t]\bigr)^{-N/2}\\
    \times\exp\left(-\frac{\|\bm x_t\|_2^2}
    {2[1+(\sigma_0^2-1)\bar\alpha_t]}\right).
\end{multline}
The true score at any time $t=1,\ldots,L$ is thus
\begin{align}
    \bm s(\bm x_t,t)&=\nabla_{\bm x_t}\log Q_t(\bm x_t)\\
    &=-\frac{\bm x_t}{1+(\sigma_0^2-1)\bar\alpha_t}.
    \label{eq def true score}
\end{align}

Equation~\eqref{eq def true score} suggests a natural choice of score model. From the training set $\mathcal D=\{\bm x^\mu\}_{\mu=1}^p$, we estimate the variance by
\begin{equation}
    \hat v_{\mathcal D}=\frac{1}{Np}\sum_{\mu=1}^p\|\bm x^\mu\|_2^2
    =\frac{1}{N}\mathrm{Tr}(\hat{\bm C}_{\mathcal D}),
    \label{eq def v_D}
\end{equation}
where $\mathrm{Tr}$ denotes the trace and
\begin{equation}
    \hat{\bm C}_{\mathcal D}=\frac{1}{p}\sum_{\mu=1}^p
    \bm x^\mu(\bm x^\mu)^\top
\end{equation}
is the empirical covariance matrix. We use $\bm M^\top$ for the transpose of a matrix $\bm M$. The estimator in Eq.~\eqref{eq def v_D} is both the mean eigenvalue of the empirical covariance matrix and the maximum likelihood estimate of the variance of a zero-mean isotropic Gaussian. Replacing $\sigma_0^2$ by $\hat v_{\mathcal D}$ and introducing a trainable matrix $\bm A\in\mathbb R^{N\times N}$, we obtain the score model
\begin{align}
    \bm s_{\bm A}(\bm x_t,t)
    &=-\frac{\bm A\bm x_t}{S_t},
    \label{eq def score main text}\\
    S_t&=1+(\hat v_{\mathcal D}-1)\bar\alpha_t.
    \label{eq def St main text}
\end{align}

The linear dependence on $\bm x_t$ in Eq.~\eqref{eq def score main text} allows us to integrate over $\bm A$ and the reverse paths analytically. As we discuss in Sec.~\ref{sec:discussion}, previous theoretical work~\cite{Merger2026} suggests that linear diffusion models share much of the qualitative behavior of the nonlinear models widely used in practice. A notable exception is that linear models do not memorize individual training examples. This limitation still leaves room to study how a model recovers the statistics of the underlying distribution. We expect some aspects of this mechanism to carry over to nonlinear models.

The training objective plays the role of the Hamiltonian in statistical mechanics. We now write it as $\mathcal L(\bm A,\mathcal D)$ to display its dependence on the training set. In Eq.~\eqref{eq def DDPM loss func main text}, we replace $\mathbb E_{\mathrm{data}}$ by the empirical average $p^{-1}\sum_{\mu=1}^p$ and divide the sum over time by $L$. This gives
\begin{multline}
    \mathcal L(\bm A,\mathcal D)=\frac{1}{L}\sum_{t=1}^L
    \frac{1}{p}\sum_{\mu=1}^p\\
    \times\mathbb E_{\bm\xi}\bigl[
    \|\sqrt{1-\bar\alpha_t}\,\bm s_{\bm A}(\bm x_t^\mu(\bm\xi),t)
    +\bm\xi\|_2^2\bigr],
    \label{eq def L of A main text}
\end{multline}
where $\bm x_t^\mu(\bm\xi)=\sqrt{\bar\alpha_t}\bm x^\mu
+\sqrt{1-\bar\alpha_t}\bm\xi$. Substituting Eq.~\eqref{eq def score main text} yields the quadratic form
\begin{equation}
    \mathcal L(\bm A,\mathcal D)
    =\mathrm{Tr}(\bm A\bm K_{\mathcal D}\bm A^\top)
    -2\gamma\,\mathrm{Tr}(\bm A)+N
    \label{eq loss func like micro energy main text}
\end{equation}
derived in Appendix~\ref{app:A}. Here we have defined the three coefficients
\begin{align}
    \gamma&=\frac{1}{L}\sum_{t=1}^L\frac{1-\bar\alpha_t}{S_t},\\
    k_1&=\frac{1}{L}\sum_{t=1}^L
    \frac{\bar\alpha_t(1-\bar\alpha_t)}{S_t^2},\\
    k_2&=\frac{1}{L}\sum_{t=1}^L
    \frac{(1-\bar\alpha_t)^2}{S_t^2}
\end{align}
and the matrix
\begin{equation}
    \bm K_{\mathcal D}=k_1\hat{\bm C}_{\mathcal D}+k_2\bm I.
    \label{eq def K D main text}
\end{equation}
In the language of statistical mechanics, $\bm K_{\mathcal D}$ acts as an interaction matrix and $\gamma$ as an external field.

The matrix $\bm A$ has $N^2$ degrees of freedom, whereas $\mathcal L(\bm A,\mathcal D)$ is of order $N$. To keep energy and entropy on the same scale in the thermodynamic limit $N\to\infty$, we rescale the inverse temperature to $N\beta$. The same scaling is used in statistical mechanical studies of dictionary learning and high-rank matrix estimation and in large-$N$ matrix models~\cite{Sakata2013,Pourkamali2025,Guionnet2026}. With this scaling, generalized Bayesian inference gives the Gibbs posterior
\begin{equation}
    P_{\mathrm{pos}}(\bm A\mid\mathcal D)
    =\frac{e^{-N\beta\mathcal L(\bm A,\mathcal D)}}
    {\mathcal Z_\beta(\mathcal D)},
    \label{eq def Gibbs posterior main text}
\end{equation}
normalized by the partition function
\begin{equation}
    \mathcal Z_\beta(\mathcal D)=\int_{\mathbb R^{N\times N}}
    d\bm A\,e^{-N\beta\mathcal L(\bm A,\mathcal D)}.
\end{equation}
Writing $\bm a_i=(A_{i1},A_{i2},\ldots,A_{iN})$ for row $i$ of $\bm A$, with $i=1,\ldots,N$, we use the measure
\[
    \int_{\mathbb R^{N\times N}}d\bm A
    =\prod_{i=1}^N\int_{\mathbb R^N}d^N\bm a_i.
\]
Henceforth we omit the integration domains and write $d\bm a_i$ for $d^N\bm a_i$ unless the dimension needs to be explicit. The partition function factors into $N$ independent $N$-dimensional Gaussian integrals. Evaluating them gives
\begin{multline}
    \mathcal Z_\beta(\mathcal D)
    =e^{-N^2\beta}\left(\frac{\pi}{N\beta}\right)^{N^2/2}\\
    \times(\det\bm K_{\mathcal D})^{-N/2}
    e^{N\beta\gamma^2\mathrm{Tr}(\bm K_{\mathcal D}^{-1})}
    \label{eq LPF main text}
\end{multline}
(see Appendix~\ref{app:B}). We call $\mathcal Z_\beta(\mathcal D)$ the \emph{posterior partition function}.

In this Bayesian description, we model the outcome of one training run by a single draw of $\bm A$ from Eq.~\eqref{eq def Gibbs posterior main text}. The inverse temperature $\beta$ controls the fluctuations in the learned parameters. In the zero-temperature limit $\beta\to\infty$, the posterior concentrates on the unique minimizer $\bm A^*=\gamma\bm K_{\mathcal D}^{-1}$ of $\mathcal L(\bm A,\mathcal D)$ (see Appendix~\ref{sec D approximation of Bayes predictive}). Intuitively, one might associate this limit with an infinite training time $\tau$, although the precise relation between temperature and training time remains unclear.

For fixed $\bm A$, the model distribution is $P_0(\bm x_0\mid\bm A)$. The predictive distribution is therefore
\begin{equation}
    P_{\mathrm{pred}}(\bm x_0\mid\mathcal D)
    =\int d\bm A\,P_0(\bm x_0\mid\bm A)
    P_{\mathrm{pos}}(\bm A\mid\mathcal D).
    \label{eq def Ppred main text}
\end{equation}
We can now give the Bayes generalization loss a physical interpretation that complements Eq.~\eqref{eq G meaning calc 2}. By the definition in Sec.~\ref{sec:bayes1},
\begin{equation}
    G(\mathcal D)=-\int d\bm x_0\,q(\bm x_0)
    \log P_{\mathrm{pred}}(\bm x_0\mid\mathcal D).
    \label{eq def G main text}
\end{equation}
Writing $\mathbb E_{\mathrm{true}}$ for the expectation over $\bm x_0\sim q$ and substituting Eqs.~\eqref{eq def Ppred main text} and~\eqref{eq def Gibbs posterior main text}, we obtain
\begin{align}
    G(\mathcal D)&=-\mathbb E_{\mathrm{true}}\Bigl[
    \log\int d\bm A\,P_0(\bm x_0\mid\bm A)
    e^{-N\beta\mathcal L(\bm A,\mathcal D)}\Bigr]\notag\\
    &\quad+\log\mathcal Z_\beta(\mathcal D)
    \label{eq G physical meaning 1}\\
    &=-\mathbb E_{\mathrm{true}}\bigl[\log Y(\bm x_0,\mathcal D)\bigr]
    +\log\mathcal Z_\beta(\mathcal D),
    \label{eq G physical meaning 2}
\end{align}
where
\[
    Y(\bm x_0,\mathcal D)=\int d\bm A\,P_0(\bm x_0\mid\bm A)
    e^{-N\beta\mathcal L(\bm A,\mathcal D)}.
\]

Equation~\eqref{eq G physical meaning 2} expresses the loss as a difference of two free energies. The first comes from weighting the integrand of the posterior partition function by the density of the model distribution evaluated at an unseen observation. The second comes from the posterior partition function itself. Omitting the conventional factor $1/\beta$, we define the \emph{generative free energy} and the \emph{posterior free energy}, respectively, as
\begin{align}
    F_{\mathrm{gen}}(\bm x_0,\mathcal D)&=-\log Y(\bm x_0,\mathcal D),
    \label{eq def gen free energy}\\
    F_{\mathrm{pos}}(\mathcal D)&=-\log\mathcal Z_\beta(\mathcal D).
\end{align}
The Bayes generalization loss is then the quenched average of the generative free energy over $\bm x_0\sim q$ minus the posterior free energy,
\begin{equation}
    G(\mathcal D)=\mathbb E_{\mathrm{true}}
    \bigl[F_{\mathrm{gen}}(\bm x_0,\mathcal D)\bigr]
    -F_{\mathrm{pos}}(\mathcal D).
\end{equation}
This difference measures the mean change in free energy when the posterior weight is multiplied by the likelihood of a new observation. It motivates asking how closely a single trained model can reproduce the prediction obtained by averaging over the posterior. By Eq.~\eqref{eq G meaning calc 2}, the loss is bounded below by the Shannon entropy $H[q(\bm x_0)]$ of the true distribution.

\subsection{Replica analysis}
\label{sec:model2}

We hold the training set $\mathcal D$ fixed and use the replica method~\cite{Mezard1987} to evaluate the quenched average over an unseen observation $\bm x_0\sim q$. The replica identity gives
\begin{align}
    G(\mathcal D)
    &=-\mathbb E_{\mathrm{true}}\!
    \left[\log P_{\mathrm{pred}}(\bm x_0\mid\mathcal D)\right]
    \label{eq def G by Etrue}\\
    &=-\lim_{n\to 0}\frac{1}{n}\log
    \mathbb E_{\mathrm{true}}\!
    \left[P_{\mathrm{pred}}(\bm x_0\mid\mathcal D)^n\right].
    \notag
\end{align}
We calculate the moment on the right for positive integers $n$ and assume that the result admits an analytic continuation to a neighborhood of $n=0$.

From Eqs.~\eqref{eq def gen likelihood} and~\eqref{eq def Ppred main text},
\begin{multline}
    P_{\mathrm{pred}}(\bm x_0\mid\mathcal D)^n
    =\prod_{a=1}^n\Biggl[
    \int d\bm A^a\,P_{\mathrm{pos}}(\bm A^a\mid\mathcal D)\\
    \times\int\Biggl(\prod_{t=1}^L d\bm x_t^a\Biggr)
    P_L(\bm x_L^a)
    \prod_{t=1}^L P(\bm x_{t-1}^a\mid\bm x_t^a,\bm A^a)
    \Biggr].
    \label{eq Ppred by product}
\end{multline}
All replicas share the same endpoint $\bm x_0^a=\bm x_0$. Each replica $a$ has its own parameter matrix $\bm A^a$ and its own reverse trajectory $\{\bm x_t^a\}_{t=1}^L$. Okajima and Takahashi~\cite{Okajima2025} likewise replicated entire trajectories in their analysis of alternating minimization.

Within each replica, the same $\bm A^a$ enters every step of the reverse process. The Gaussian integral over this matrix therefore couples different times. To describe these correlations, we introduce an order parameter for each replica,
\begin{equation}
    C_{ts}^a=\frac{1}{N}(\bm x_t^a)^\top
    \bm K_{\mathcal D}^{-1}\bm x_s^a,
    \label{eq def time corr order parameter main text}
\end{equation}
with $t,s=1,\ldots,L$. This is the only order parameter needed in the replica calculation (Appendix~\ref{app:C}). Through $\bm K_{\mathcal D}$ in Eq.~\eqref{eq def K D main text}, the entire training set mediates the correlations between the states generated at different times.

We do not average $G(\mathcal D)$ over training sets. As we show below, the dependence on $\mathcal D$ enters through the eigenvalue distribution of $\bm K_{\mathcal D}$. This matrix is real and symmetric by Eq.~\eqref{eq def K D main text}, so an orthogonal matrix $\bm U$ diagonalizes it. Suppressing the replica index and rotating to the eigenbasis, we write $\bm u_t=\bm U^\top\bm x_t$ and $\bm u_s=\bm U^\top\bm x_s$. Then
\begin{align}
    C_{ts}&=\frac{1}{N}\bm x_t^\top
    \bm K_{\mathcal D}^{-1}\bm x_s\notag\\
    &=\frac{1}{N}\sum_{i=1}^N\frac{u_{ti}u_{si}}{\kappa_i},
    \label{eq def time corr C by eigen}
\end{align}
where $u_{ti}$ and $u_{si}$ are the $i$th components of $\bm u_t$ and $\bm u_s$. The diagonal entries of $\bm K_{\mathcal D}^{-1}$ in this basis are the reciprocals of the eigenvalues $\kappa_i$ of $\bm K_{\mathcal D}$. If $\lambda_i$ is the corresponding eigenvalue of the empirical covariance matrix $\hat{\bm C}_{\mathcal D}$, then $\kappa_i=k_1\lambda_i+k_2$.

To calculate the replicated moment, we integrate over the parameter matrices and the paths $\bm x_1,\ldots,\bm x_L$, then average over $\bm x_0$. We evaluate the remaining integral over the time correlations in Eq.~\eqref{eq def time corr order parameter main text} by the saddle-point method. To close the saddle-point equations, we make the usual assumption of replica symmetry,
\begin{equation}
    C_{ts}^a=C_{ts},\qquad a=1,\ldots,n.
\end{equation}
Let $\bm C$ have entries $C_{ts}$ and let $\widetilde{\bm C}$ have entries $\widetilde C_{ts}$, the Fourier variables conjugate to $C_{ts}$.\footnote{We also impose replica symmetry on the conjugate variables.}
In the high-dimensional limit, the Bayes generalization loss per degree of freedom, $g(\mathcal D)=\lim_{N\to\infty}G(\mathcal D)/N$, is
\begin{widetext}
\begin{align}
    g(\mathcal D)
    &=\lim_{N\to\infty}\Biggl[\frac{1}{2}\log(2\pi)
    -\sum_{t\le s}\widetilde C_{ts}^* C_{ts}^*
    +\frac{1}{2}\log\det\bm V(\bm C^*)\notag\\
    &\quad+\frac{1}{2N}\sum_{i=1}^N
    \log\det\bm J_i(\bm C^*,\widetilde{\bm C}^*)
    +\frac{\sigma_0^2}{2N}\sum_{i=1}^N
    z_i(\bm C^*,\widetilde{\bm C}^*)\Biggr].
    \label{eq g of D result}
\end{align}
The entries $C_{ts}^*$ and $\widetilde C_{ts}^*$ of $\bm C^*$ and $\widetilde{\bm C}^*$ are the saddle-point values for all $t,s=1,\ldots,L$. The matrices $\bm V(\bm C)$ and $\bm J_i(\bm C,\widetilde{\bm C})$ and the scalar $z_i(\bm C,\widetilde{\bm C})$ are given by
\begin{align}
    \bigl(\bm V(\bm C)\bigr)_{ts}
    &=(1-\alpha_t)\delta_{ts}+\frac{1}{2\beta}
    \left(\frac{1-\alpha_t}{S_t\sqrt{\alpha_t}}\right)
    \left(\frac{1-\alpha_s}{S_s\sqrt{\alpha_s}}\right) C_{ts},
    \label{eq def Vts in main text}\\
    \bigl(\bm J_i(\bm C,\widetilde{\bm C})\bigr)_{ts}
    &=\bigl(\bm B_i^\top\bm V(\bm C)^{-1}\bm B_i\bigr)_{ts}
    +\delta_{tL}\delta_{sL}
    +\frac{1+\delta_{ts}}{\kappa_i}\widetilde C_{ts},
    \label{eq def Ji in main text}\\
    z_i(\bm C,\widetilde{\bm C})
    &=\bm e_1^\top\bm V(\bm C)^{-1}\bm e_1
    -\bigl[\bm B_i^\top\bm V(\bm C)^{-1}\bm e_1\bigr]^\top
    \bm J_i(\bm C,\widetilde{\bm C})^{-1}
    \bigl[\bm B_i^\top\bm V(\bm C)^{-1}\bm e_1\bigr].
    \label{eq def zi in main text}
\end{align}
\end{widetext}
Here $\bm e_1=(1,0,\ldots,0)^\top\in\mathbb R^L$. For $t=1,\ldots,L$ and $i=1,\ldots,N$, define
\[
    f_{ti}=\frac{1}{\sqrt{\alpha_t}}
    -\frac{\gamma}{\kappa_i}\frac{1-\alpha_t}{S_t\sqrt{\alpha_t}}.
\]
Each matrix $\bm B_i\in\mathbb R^{L\times L}$ then has the form
\begin{equation}
    \bm B_i=
    \begin{pmatrix}
    -f_{1i}&0&\cdots&\cdots&0\\
    1&-f_{2i}&\ddots&&\vdots\\
    0&\ddots&\ddots&\ddots&\vdots\\
    \vdots&\ddots&1&-f_{L-1,i}&0\\
    0&\cdots&0&1&-f_{Li}
    \end{pmatrix}.
\end{equation}

The first term in Eq.~\eqref{eq g of D result} is constant. The second sums the products of the order parameter and its conjugate over all time pairs $t\le s$. The third term encodes temporal correlations through $\bm V$, which depends on the noise schedule, the time dependence of the score model, and the order parameter [Eq.~\eqref{eq def Vts in main text}]. The fourth and fifth terms describe how interactions between different times contribute to the loss per degree of freedom through $\bm V$ and $\bm J_i$ [Eqs.~\eqref{eq def Ji in main text} and~\eqref{eq def zi in main text}].

Although the training objective is a sum of single-time losses and both diffusion processes are Markovian, the replica calculation shows that generalization depends on correlations across \emph{all} times. The structure of the training set, the noise schedule, and the form of the score model jointly determine these correlations.

Appendix~\ref{app:C4} derives the saddle-point equations. We solve the resulting coupled algebraic equations for $C_{ts}$ and $\widetilde C_{ts}$ numerically by successive substitution.

\section{Results}
\label{sec:results}

\subsection{Bayes generalization loss as a function of temperature and sample size}
\label{sec:results1}

We first examine how the loss in Eq.~\eqref{eq g of D result} depends on the sample-to-dimension ratio $\alpha=p/N$ and the temperature $T=1/\beta$. For the linear score model, the training data enter the loss only through their empirical covariance matrix. We therefore consider the proportional limit $N,p\to\infty$ at fixed $\alpha$.

To isolate the part of the loss that depends on the model, we subtract the entropy of the true distribution per degree of freedom. For $q(\bm x_0)=\mathcal N(\bm 0,\sigma_0^2\bm I)$, this entropy is $H[q]/N=\tfrac{1}{2}\log(2\pi\sigma_0^2)+\tfrac{1}{2}$. The excess loss is thus
\begin{widetext}
\begin{equation}
\begin{aligned}
 g_{\mathrm{excess}}(\mathcal D)
 &=g(\mathcal D)-\lim_{N\to\infty}\frac{1}{N}H[q]\\
 &=\lim_{N\to\infty}\Biggl[
 \frac{1}{2}\log\det\bm V(\bm C^*)
 -\sum_{t\leq s}\widetilde C_{ts}^{*}C_{ts}^{*}
 +\frac{1}{2N}\sum_{i=1}^N\log\det\bm J_i(\bm C^*,\widetilde{\bm C}^*)\\
 &\hspace{28mm}
 +\frac{\sigma_0^2}{2N}\sum_{i=1}^N z_i(\bm C^*,\widetilde{\bm C}^*)
 -\frac{1}{2}\log\sigma_0^2-\frac{1}{2}\Biggr].
\end{aligned}
\label{eq def g excess main text}
\end{equation}
\end{widetext}
This is the Kullback--Leibler divergence from $q$ to the predictive distribution per degree of freedom and is therefore nonnegative.

\begin{figure*}[t]
\centering
\includegraphics[width=0.90\textwidth]{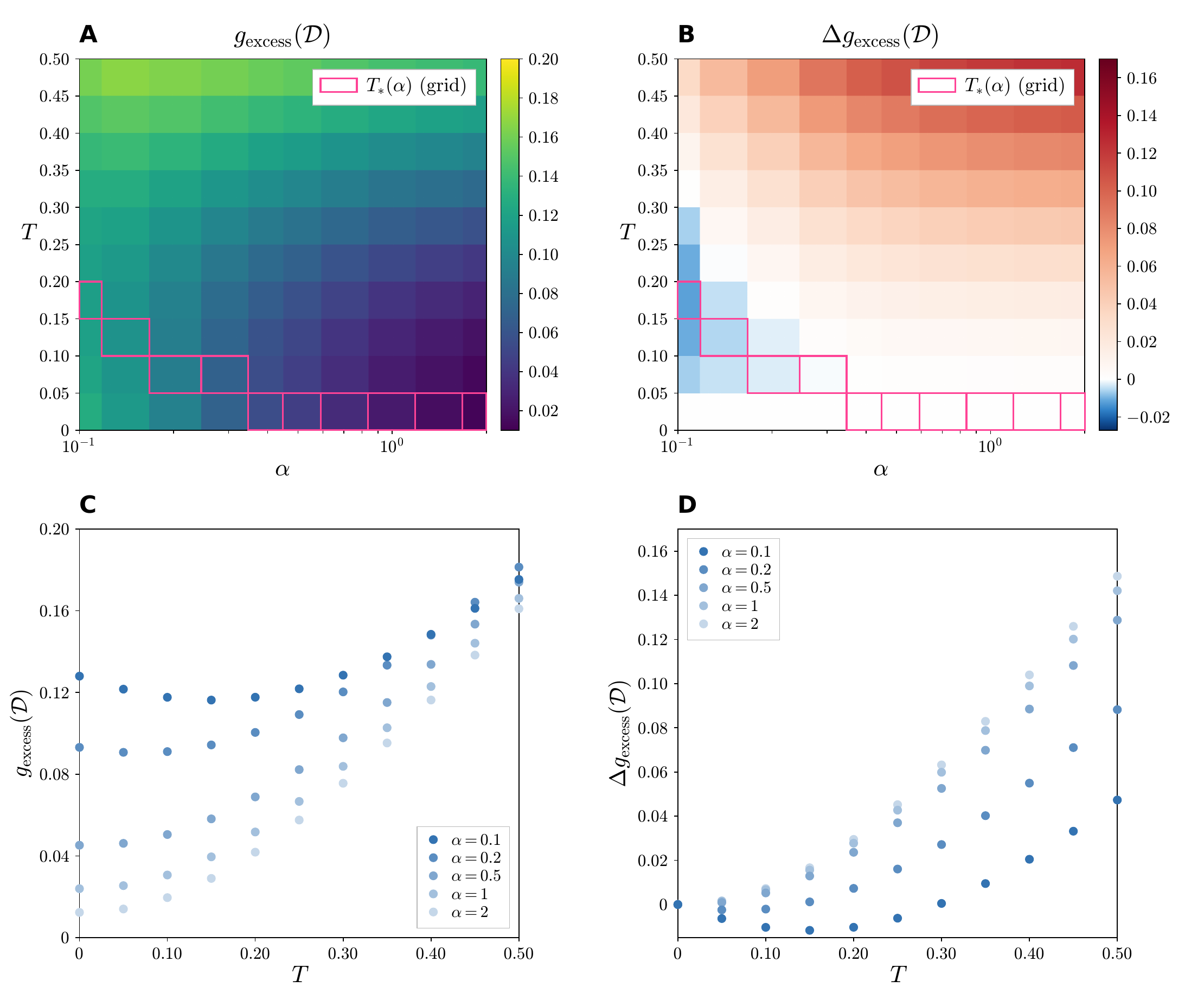}
\caption{Excess loss as a function of the sample-to-dimension ratio $\alpha=p/N$ and temperature $T$.
(A) $g_{\mathrm{excess}}(\mathcal D)$.
(B) Change relative to the zero-temperature limit,
$\Delta g_{\mathrm{excess}}(\mathcal D)\equiv g_{\mathrm{excess}}(\mathcal D)-\lim_{T\to0}g_{\mathrm{excess}}(\mathcal D)$.
In (A) and (B), the horizontal axis is logarithmic (base 10). Each cell shows the value at the lower edge of its temperature interval. Pink outlines mark the minimum for each $\alpha$ on the grid with spacing $\Delta T=0.05$.
(C) $g_{\mathrm{excess}}(\mathcal D)$ and (D) $\Delta g_{\mathrm{excess}}(\mathcal D)$ as functions of $T$ at fixed $\alpha$. From darkest to lightest blue, the points correspond to $\alpha\simeq0.1,\,0.2,\,0.5,\,1,\,2$. All panels use $N=1024$, $L=1000$, and $\sigma_0=2$.}
\label{fig:g_excess_heatmap}
\end{figure*}

We use $N=1024$ and $\sigma_0=2$, with $L=1000$ diffusion steps in both training and generation. In the saddle-point equations and in $g_{\mathrm{excess}}(\mathcal D)$, we evaluate each spectral average as an arithmetic mean over all $N$ eigenvalues of $\hat{\bm C}_{\mathcal D}$, counting zero eigenvalues with their multiplicity.

Writing $\beta_t\equiv 1-\alpha_t$ for the noise variance at step $t$, we use the linear schedule
\begin{equation}
 \beta_t=\beta_1+\frac{t-1}{L-1}(\beta_L-\beta_1).
\end{equation}
We fix $\beta_1=10^{-4}$ and choose $\beta_L\simeq0.01821$ so that $\bar\alpha_L=10^{-4}$. For each $\alpha$, we use the same training set $\mathcal D$ throughout.

The excess loss is generally smallest at low temperatures and large sample sizes [Fig.~\ref{fig:g_excess_heatmap}(A)]. For small training sets, however, the minimum is clearly separated from zero temperature. Subtracting the zero-temperature value makes the effect particularly clear [Fig.~\ref{fig:g_excess_heatmap}(B)]. The negative values identify a range of temperatures over which fluctuations in the parameters improve Bayesian prediction. The temperature profiles in Figs.~\ref{fig:g_excess_heatmap}(C) and \ref{fig:g_excess_heatmap}(D) show how a broad minimum develops as $\alpha$ decreases. This observation suggests that fluctuations in the learned parameters may contribute to generalization when data are scarce.

\subsection{Distances along a single training trajectory}
\label{sec:results2}

Can a single training run reproduce the effect of averaging over an ensemble of parameters? To address this question, we train the model of Sec.~\ref{sec:model1} and track the model distribution $P_0(\bm x_0\mid\bm A(\tau))$ as a function of training time $\tau$. We compare it with two fixed distributions. The first is the predictive distribution $P_{\mathrm{pred}}^{T_*}(\bm x_0\mid\mathcal D)$ at the temperature $T_*$ that minimizes $g_{\mathrm{excess}}(\mathcal D)$. The second is the true distribution $q(\bm x_0)=\mathcal N(\bm 0,\sigma_0^2\bm I)$, with $\sigma_0^2\ne1$. Only $P_0$ varies along the training trajectory.

We represent the three pairwise distances as the sides of a triangle. This requires a measure of separation that satisfies the triangle inequality. Wasserstein distances have this property and quantify the minimum cost of transporting probability mass from one distribution to another~\cite{Villani2009}. The connection between forward diffusion and optimal transport with a quadratic cost~\cite{Biroli2026} further motivates our choice of the 2-Wasserstein distance. For distributions $P$ and $Q$ with finite second moments, it is defined by
\begin{equation}
 W_2(P,Q)=\left[\min_{\pi\in\Pi(P,Q)}
 \int\|\bm x-\bm y\|_2^2\,d\pi(\bm x,\bm y)\right]^{1/2},
 \label{eq D Wasserstein in main text}
\end{equation}
where $\Pi(P,Q)$ is the set of joint distributions with marginals $P$ and $Q$.

\begin{figure*}[t]
\centering
\includegraphics[width=\textwidth]{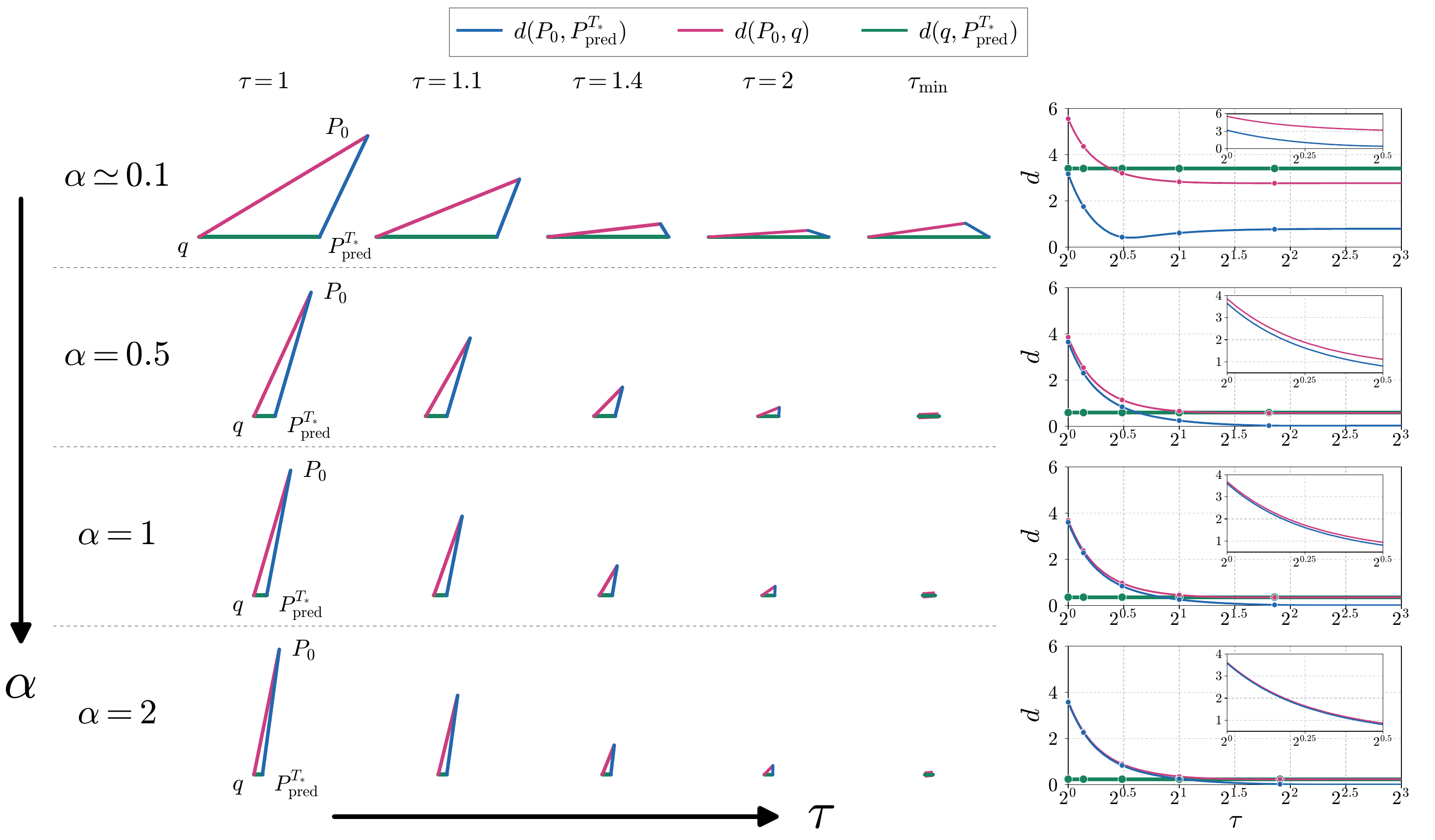}
\caption{Evolution of the distances among the model distribution $P_0$, the predictive distribution $P_{\mathrm{pred}}^{T_*}$, and the true distribution $q$.
From top to bottom, $\alpha\simeq0.1,\,0.5,\,1,\,2$ ($p=102,\,512,\,1024,\,2048$). Refining the temperature grid in the intervals outlined in pink in Fig.~\ref{fig:g_excess_heatmap} to $\Delta T=0.001$ gives $T_*=0.150,\,0.011,\,0.004,\,0.003$, respectively.
Within each row, the predictive distribution is fixed at $T_*$ and $P_0$ follows the gradient flow.
Left panels show triangles on a common scale at $\tau=1,\,1.1,\,1.4,\,2,\,\tau_{\min}$, where $\tau_{\min}$ minimizes $d(P_0,q)$ over the observed times in $1\leq\tau\leq8$ for that row. The blue, pink, and green sides represent $d(P_0,P_{\mathrm{pred}}^{T_*})$, $d(P_0,q)$, and $d(q,P_{\mathrm{pred}}^{T_*})$, respectively. Each length is the root mean square of the marginal 2-Wasserstein distances along the eigenvectors of $\bm K_{\mathcal D}$. The arrows indicate increasing $\alpha$ (downward) and $\tau$ (rightward).
Right panels show the three lengths versus training time on a base-2 logarithmic axis. Circles mark the five snapshots. Insets enlarge the blue and pink curves for $1\leq\tau\leq 2^{0.5}$. Error bars show estimated standard errors over $B=2$ independent trials, each with $M=8$ posterior draws, at fixed training data and initialization.}
\label{fig:triangle dynamics}
\end{figure*}

In high dimensions, the Wasserstein distance between two empirical distributions can substantially overestimate the distance between the underlying distributions~\cite{LedouxZhu2021,PappSherlock2022}. We instead compare one-dimensional marginals along a common set of orthogonal directions. Let $\bm\psi_1,\ldots,\bm\psi_N$ be an orthonormal eigenbasis of $\bm K_{\mathcal D}$. Since $\bm K_{\mathcal D}=k_1\hat{\bm C}_{\mathcal D}+k_2\bm I$, these are also principal axes of the training data. For $\bm x\sim P$ and $\bm y\sim Q$, denote the distributions of $\bm\psi_i^\top\bm x$ and $\bm\psi_i^\top\bm y$ by $P_i$ and $Q_i$, respectively. We take the root mean square of the distances along these axes,
\begin{equation}
 d(P,Q)=\left[\frac{1}{N}\sum_{i=1}^N W_2^2(P_i,Q_i)\right]^{1/2}.
 \label{eq D projected Wasserstein in main text}
\end{equation}

We choose the basis from the training set alone, before comparing the distributions. We use all directions with equal weight for every pair, without selecting directions that favor agreement between $P_0$ and $P_{\mathrm{pred}}^{T_*}$. Since $q$ is isotropic, its marginal is the same in every direction. How closely the two models reproduce the same anisotropy in the training data depends on what each learns. The principal axes therefore provide a natural basis for asking whether, in this respect, $P_0$ more closely resembles $q$ or $P_{\mathrm{pred}}^{T_*}$.

The marginals of $P_0$ and $q$ are Gaussian. We approximate each marginal of $P_{\mathrm{pred}}^{T_*}$ by a Gaussian mixture using draws from the posterior. We can thus evaluate the distances directly from variances or quantile functions, without constructing empirical distributions of high-dimensional outputs (Appendix~\ref{sec D three distances}). The projected distance $d$ satisfies the triangle inequality. It is insensitive to dependence across directions, so $d(P,Q)=0$ need not imply equality of the full joint distributions.

The quadratic loss in Eq.~\eqref{eq loss func like micro energy main text} has a unique minimum at $\bm A^*=\gamma\bm K_{\mathcal D}^{-1}$. To follow a single training run, we consider the continuous-time limit of gradient descent,
\begin{equation}
 \frac{d\bm A(\tau)}{d\tau}
 =-\left.\frac{\partial\mathcal L(\bm A,\mathcal D)}{\partial\bm A}
 \right.
 \label{eq def A gradient decent equation}
\end{equation}
Starting from $\bm A(0)$, the solution is
\begin{equation}
 \bm A(\tau)=\bm A^*+
 \bigl(\bm A(0)-\bm A^*\bigr)e^{-2\tau\bm K_{\mathcal D}}.
 \label{eq D learning trajectory in main text}
\end{equation}
We draw the entries of $\bm A(0)$ independently from $\mathcal N(0,1/N)$. Since $\bm K_{\mathcal D}$ is positive definite, $\bm A(\tau)$ converges to $\bm A^*$ as $\tau\to\infty$. Once the initial condition is fixed, the trajectory is deterministic. This allows us to study how the triangle evolves without introducing stochastic updates or a choice of step size.

For each $\alpha$, we approximate the predictive distribution by an equally weighted mixture of the model distributions for $M=8$ independent draws of $\bm A$ from the posterior. The same eight matrices are used at every $\tau$ within a trial. We perform $B=2$ independent trials with the training set and initial condition held fixed. We evaluate the marginal distances using Gaussian variances or numerical integration of quantile functions, as described in Appendices~\ref{sec D approximation of Bayes predictive} and~\ref{sec D three distances}. All other parameters are as in Sec.~\ref{sec:results1}.

Figure~\ref{fig:triangle dynamics} shows the resulting triangles and the evolution of their side lengths. For each row, we solved the saddle-point equations again at intervals of $\Delta T=0.001$ within the temperature interval outlined in Fig.~\ref{fig:g_excess_heatmap}. The minima occur at $T_*(0.1)\simeq0.150$, $T_*(0.5)\simeq0.011$, $T_*(1)\simeq0.004$, and $T_*(2)\simeq0.003$. At all four sample sizes, the blue side, $d(P_0,P_{\mathrm{pred}}^{T_*})$, initially shortens faster than the pink side, $d(P_0,q)$. The difference is most pronounced for the smallest training set.

What happens later depends on the length of the fixed green side, $d(q,P_{\mathrm{pred}}^{T_*})$. For $\alpha\simeq0.1$ ($p=102$), the predictive distribution itself is far from $q$. As the model approaches the predictive distribution, the triangle inequality then forces it to remain far from $q$. Generalization is poor in this regime. For the three larger training sets ($\alpha=0.5,\,1,\,2$), the green side is short. As the blue side nearly vanishes, the pink and green curves in the right panels nearly coincide. In these cases, the single model and the Bayesian predictor generalize to almost the same extent under the projected distance.

The simplicity of the Gaussian target raises a possible alternative explanation. If both models readily learn $q$, their agreement might be a by-product of successful generalization. The smallest training set helps distinguish these possibilities. At $\alpha\simeq0.1$, the gap between the pink and blue curves late in training is particularly large. The model approaches the predictive distribution even though it remains far from $q$. Agreement with the Bayesian predictor thus persists over a wider range of sample sizes than good generalization does.

The training algorithm has access only to the data and therefore cannot directly minimize $D_{\mathrm{KL}}(q\mid\mid P_0)$. The results suggest a possible indirect route. A single model may implicitly approximate the predictive distribution selected by minimizing $D_{\mathrm{KL}}(q\mid\mid P_{\mathrm{pred}}^T)$ over $T$. With sufficient data, that distribution is itself close to $q$. In this picture the model can benefit from Bayesian prediction without explicitly evaluating the divergence.

\section{Discussion}
\label{sec:discussion}

How far might these findings extend beyond linear score models? Despite their limited expressive power, linear models capture several features of generalization in nonlinear diffusion models. Merger and Goldt~\cite{Merger2026} found qualitatively similar dependence of training and test losses on training set size in linear and nonlinear models. Linear theory also predicts that a model will underestimate the variance in the null space of the empirical covariance matrix. They observed the same effect in nonlinear models even in the absence of sample memorization. Whether nonlinear models also approach the predictive distribution during training remains an open question.

A different route to Bayesian prediction arises in diffusion transformers. Fu \emph{et al.}~\cite{Fu2026} showed theoretically that a diffusion transformer pretrained across tasks can learn the predictive distribution conditional on a finite set of examples supplied at inference. In their setting, the uncertainty concerns the unknown rule that generated the examples. Here it concerns the parameters of the diffusion model itself. The emergence of predictive behavior from these two sources of uncertainty suggests that Bayesian prediction may play a broader role in generalization in diffusion models.

Vastola~\cite{Vastola2025} approached generalization through fluctuations in the training signal. Even with the training set fixed, a noisy observation $\bm x_t$ can originate from different training examples $\bm x^\mu$. Uncertainty about its origin gives rise to variance in the denoising target and hence to fluctuations in the learned score field. Using a path integral, Vastola calculated the model distribution averaged over an ensemble of such fields.

Our approach also averages the model distribution over fluctuations in learning. Here the fluctuations enter through a Gibbs posterior over the model parameters. Its Hamiltonian is the DDPM objective, which measures the error in estimating the score associated with the corruption of a training example. The thermal fluctuations in our model thus have a natural connection to the variability of the denoising target studied by Vastola. Both analyses suggest that fluctuations can aid generalization.

\section{Conclusion}
\label{sec:conclusion}

Our results suggest a mechanism by which a diffusion model can generalize from relatively few examples. A single training run may implicitly approximate the predictive distribution at the temperature that minimizes the Bayes generalization loss. How well the model generalizes then depends on how closely this predictive distribution approximates the data distribution.

We arrived at this picture by formulating diffusion modeling within generalized Bayesian inference. For a linear score model, the replica method yields an expression for the Bayes generalization loss that retains correlations between every pair of times in the reverse process. When training data are scarce, the loss is minimized at a nonzero temperature. Together with the dynamics of a single trained model, this result suggests that learning to denoise at many noise levels may capture some of the benefits of averaging over fluctuations in the learned parameters.

\begin{acknowledgments}
This work was supported by JSPS KAKENHI Grant No.~JP25K21296. The author thanks Yoshiyuki Kabashima, Kentaro Kaba, Naoki Hayashi, and Atsuyoshi Muta for their insightful questions and comments at conferences in Japan.
\end{acknowledgments}

\section*{Data availability}
The data and code supporting the findings of this study are available from the author upon reasonable request.

\appendix

\section{Derivation of the denoising score matching loss}
\label{app:A}

For a DDPM with score model $\bm s_{\bm A}(\bm x_t,t)$, the denoising
score matching (DSM) loss is
\begin{equation}
\begin{aligned}
    \mathcal L(\bm A,\mathcal D)
    &=\frac{1}{L}\sum_{t=1}^{L}\frac{1}{p}\sum_{\mu=1}^{p}\\
    &\quad{}\times\mathbb E_{\bm\xi}\!\left[
    \left\|\sqrt{1-\bar\alpha_t}\,
    \bm s_{\bm A}(\bm x_t^\mu(\bm\xi),t)+\bm\xi\right\|_2^2
    \right].
\end{aligned}
\end{equation}
Here $\bm\xi\sim\mathcal N(\bm 0,\bm I)$. As in the main text, the loss
is averaged over the $L$ time steps and the $p$ training examples.
The expansion is the same at every step, so the arguments of
$\bm s_{\bm A}$ are suppressed. Expanding the square gives
\begin{equation}
\begin{aligned}
    \mathcal L(\bm A,\mathcal D)
    &=\frac{1}{Lp}\sum_{t,\mu}
    \Bigl\{(1-\bar\alpha_t)
    \mathbb E_{\bm\xi}[\bm s_{\bm A}^\top\bm s_{\bm A}]\\
    &\quad{}+2\sqrt{1-\bar\alpha_t}\,
    \mathbb E_{\bm\xi}[\bm s_{\bm A}^\top\bm\xi]
    +\mathbb E_{\bm\xi}[\bm\xi^\top\bm\xi]\Bigr\}.
\end{aligned}
\label{eq def loss func app}
\end{equation}
The last expectation in Eq.~\eqref{eq def loss func app} is simply
$\mathbb E_{\bm\xi}[\bm\xi^\top\bm\xi]=N$.

To evaluate the first two expectations, substitute the linear score model
\begin{equation}
    \bm s_{\bm A}(\bm x_t,t)=-\frac{\bm A\bm x_t}{S_t}
    \label{eq def score app}
\end{equation}
into Eq.~\eqref{eq def loss func app}. The parameters are
\begin{align}
    S_t&=1+(\hat v_{\mathcal D}-1)\bar\alpha_t,\\
    \hat v_{\mathcal D}&=\frac{1}{N}\mathrm{Tr}(\hat{\bm C}_{\mathcal D}),\\
    \hat{\bm C}_{\mathcal D}&=\frac{1}{p}\sum_{\mu=1}^p
    \bm x^\mu\bm x^{\mu\top}.
\end{align}
Here $\hat{\bm C}_{\mathcal D}$ is the empirical covariance matrix.
At time $t$, the forward process maps the $\mu$th training example to
\[
    \bm x_t^\mu(\bm\xi)=\sqrt{\bar\alpha_t}\,\bm x^\mu
    +\sqrt{1-\bar\alpha_t}\,\bm\xi.
\]
The corresponding score in Eq.~\eqref{eq def score app} is
\[
    \bm s_{\bm A}
    =-\frac{\bm A}{S_t}\left(\sqrt{\bar\alpha_t}\,\bm x^\mu
    +\sqrt{1-\bar\alpha_t}\,\bm\xi\right).
\]
The first expectation therefore becomes
\begin{equation}
\begin{aligned}
    \mathbb E_{\bm\xi}[\bm s_{\bm A}^\top\bm s_{\bm A}]
    &=\frac{1}{S_t^2}\Bigl(
    \bar\alpha_t\bm x^{\mu\top}\bm A^\top\bm A\bm x^\mu\\
    &\quad{}+(1-\bar\alpha_t)
    \mathbb E_{\bm\xi}[\bm\xi^\top\bm A^\top\bm A\bm\xi]\Bigr).
\end{aligned}
\end{equation}
The remaining noise average is
\begin{align}
    \mathbb E_{\bm\xi}[\bm\xi^\top\bm A^\top\bm A\bm\xi]
    &=\mathbb E_{\bm\xi}\!\left[
    \sum_{i,j,k} A_{ij}A_{ik}\xi_j\xi_k\right]\\
    &=\sum_{i,j,k}A_{ij}A_{ik}\delta_{jk}\\
    &=\sum_{i,j}A_{ij}^2\\
    &=\mathrm{Tr}(\bm A\bm A^\top).
\end{align}
It follows that
\begin{equation}
\begin{aligned}
    \mathbb E_{\bm\xi}[\bm s_{\bm A}^\top\bm s_{\bm A}]
    &=\frac{1}{S_t^2}\Bigl(
    \bar\alpha_t\bm x^{\mu\top}\bm A^\top\bm A\bm x^\mu\\
    &\quad{}+(1-\bar\alpha_t)
    \mathrm{Tr}(\bm A\bm A^\top)\Bigr).
\end{aligned}
\label{eq def Exp 1}
\end{equation}
For the cross term in Eq.~\eqref{eq def loss func app},
$\mathbb E_{\bm\xi}[\bm\xi]=\bm 0$ gives
\begin{align}
    \mathbb E_{\bm\xi}[\bm s_{\bm A}^\top\bm\xi]
    &=-\frac{\sqrt{1-\bar\alpha_t}}{S_t}
    \mathbb E_{\bm\xi}[\bm\xi^\top\bm A^\top\bm\xi]\\
    &=-\frac{\sqrt{1-\bar\alpha_t}}{S_t}
    \sum_{i,j}A_{ij}\mathbb E_{\bm\xi}[\xi_i\xi_j]\\
    &=-\frac{\sqrt{1-\bar\alpha_t}}{S_t}
    \sum_{i,j}A_{ij}\delta_{ij}\\
    &=-\frac{\sqrt{1-\bar\alpha_t}}{S_t}\sum_i A_{ii}\\
    &=-\frac{\sqrt{1-\bar\alpha_t}}{S_t}\mathrm{Tr}(\bm A).
    \label{eq def Exp2}
\end{align}
The average over training examples satisfies
\begin{equation}
\begin{aligned}
    &\frac{1}{p}\sum_{\mu=1}^p
    \bm x^{\mu\top}\bm A^\top\bm A\bm x^\mu\\
    &\qquad=\mathrm{Tr}\!\left[\bm A\left(\frac{1}{p}
    \sum_{\mu=1}^p\bm x^\mu\bm x^{\mu\top}\right)\bm A^\top\right]\\
    &\qquad=\mathrm{Tr}(\bm A\hat{\bm C}_{\mathcal D}\bm A^\top).
\end{aligned}
\end{equation}
Combining this identity with Eqs.~\eqref{eq def Exp 1}
and~\eqref{eq def Exp2} and $\mathbb E_{\bm\xi}[\bm\xi^\top\bm\xi]=N$
yields
\begin{equation}
\begin{aligned}
    \mathcal L(\bm A,\mathcal D)
    &=\frac{1}{L}\sum_{t=1}^L\frac{\bar\alpha_t(1-\bar\alpha_t)}{S_t^2}
    \mathrm{Tr}(\bm A\hat{\bm C}_{\mathcal D}\bm A^\top)\\
    &\quad{}+\frac{1}{L}\sum_{t=1}^L\left(\frac{1-\bar\alpha_t}{S_t}\right)^2
    \mathrm{Tr}(\bm A\bm A^\top)\\
    &\quad{}-\frac{2}{L}\sum_{t=1}^L\frac{1-\bar\alpha_t}{S_t}
    \mathrm{Tr}(\bm A)+N.
\end{aligned}
\end{equation}

For the statistical mechanics analysis, it is convenient to write
the loss as a microscopic energy. We collect the time averages into
three coefficients,
\begin{equation}
\begin{aligned}
    \gamma&=\frac{1}{L}\sum_{t=1}^L\frac{1-\bar\alpha_t}{S_t},\\
    k_1&=\frac{1}{L}\sum_{t=1}^L
    \frac{\bar\alpha_t(1-\bar\alpha_t)}{S_t^2},\\
    k_2&=\frac{1}{L}\sum_{t=1}^L\frac{(1-\bar\alpha_t)^2}{S_t^2}
\end{aligned}
\end{equation}
and define the matrix
\begin{equation}
    \bm K_{\mathcal D}=k_1\hat{\bm C}_{\mathcal D}+k_2\bm I,
    \label{eq def K D}
\end{equation}
which depends explicitly on the empirical covariance of the training
data. The loss then takes the compact form
\begin{equation}
    \mathcal L(\bm A,\mathcal D)
    =\mathrm{Tr}(\bm A\bm K_{\mathcal D}\bm A^\top)
    -2\gamma\,\mathrm{Tr}(\bm A)+N.
    \label{eq loss func like micro energy}
\end{equation}

\section{Derivation of the posterior partition function}
\label{app:B}

Let $\bm a_i=(A_{i1},A_{i2},\ldots,A_{iN})$ denote row $i$ of
$\bm A$, with $i=1,\ldots,N$. The two traces in
Eq.~\eqref{eq loss func like micro energy} can be written as
\begin{align}
    \mathrm{Tr}(\bm A\bm K_{\mathcal D}\bm A^\top)
    &=\sum_{i=1}^N\bm a_i\bm K_{\mathcal D}\bm a_i^\top,\\
    \mathrm{Tr}(\bm A)&=\sum_{i=1}^N(\bm a_i)_i
    =\sum_{i=1}^N\bm e_i^\top\bm a_i^\top,
\end{align}
where $\bm e_i$ is the column vector with a 1 in position $i$ and
zeros elsewhere. The loss thus separates into a sum of independent
quadratic functions, one for each row. Evaluating the $N$-dimensional
Gaussian integral for each row and multiplying the $N$ results gives
the posterior partition function
\begin{align}
    \mathcal Z_\beta(\mathcal D)
    &=\int e^{-\beta N\mathcal L(\bm A,\mathcal D)}\,d\bm A\\
    &=e^{-N^2\beta}\left(\frac{\pi}{N\beta}\right)^{N^2/2}
    [\det(\bm K_{\mathcal D})]^{-N/2}\notag\\
    &\quad{}\times e^{N\beta\gamma^2\mathrm{Tr}(\bm K_{\mathcal D}^{-1})}.
    \label{eq LPF}
\end{align}

\onecolumngrid
\begingroup
\allowdisplaybreaks[2]
\section{Replica calculation of the Bayes generalization loss}
\label{app:C}

\subsection{Averaging the replicated predictive distribution over the model parameters}
\label{app:C1}

For a fixed training set $\mathcal D$, the Bayesian predictive
distribution determines the Bayes generalization loss through
\begin{equation}
    G(\mathcal D)=-\mathbb E_{\mathrm{true}}\!
    \left[\log P_{\mathrm{pred}}(\bm x_0\mid\mathcal D)\right].
    \label{eq def G App}
\end{equation}
Here $\mathbb E_{\mathrm{true}}$ denotes the average over an unseen
observation $\bm x_0$ drawn from the true distribution
$q(\bm x_0)=\mathcal N(\bm 0,\sigma_0^2\bm I)$.
Equations~\eqref{eq def gen likelihood} and
\eqref{eq def Ppred main text} express the predictive distribution
as an integral over the parameter matrix $\bm A$ and the reverse
diffusion path $\{\bm x_t\}_{t=1}^L$,
\begin{align}
    P_{\mathrm{pred}}(\bm x_0\mid\mathcal D)
    &=\int d\bm A\,P_0(\bm x_0\mid\bm A) P_{\mathrm{pos}}(\bm A\mid\mathcal D)\\
    &=\int d\bm A\int\!\left(\prod_{t=1}^L d\bm x_t\right)
    \left[\prod_{t=1}^L P(\bm x_{t-1}\mid\bm x_t,\bm A)\right]
    P_L(\bm x_L)P_{\mathrm{pos}}(\bm A\mid\mathcal D).
\end{align}
At finite $N$, the quenched average of the $n$th power of the
predictive density has the expansion
\begin{align*}
    \mathbb E_{\mathrm{true}}\! \left[P_{\mathrm{pred}}(\bm x_0\mid\mathcal D)^n\right]
    &=1+n\mathbb E_{\mathrm{true}}\!
    \left[\log P_{\mathrm{pred}}(\bm x_0\mid\mathcal D)\right]+O(n^2)\\
    &=1-nG(\mathcal D)+O(n^2).
\end{align*}
Taking the logarithm and extracting the term linear in $n$ gives
\begin{equation}
    G(\mathcal D)=-\lim_{n\to0}\frac{1}{n}\log\mathbb E_{\mathrm{true}}\!
    \left[P_{\mathrm{pred}}(\bm x_0\mid\mathcal D)^n\right].
    \label{eq replica limit G App}
\end{equation}
We first evaluate the quenched average for positive integers $n$.
We assume that the result admits an analytic
continuation to a neighborhood of $n=0$.
At fixed $\bm x_0$, we label the $n$ sets of integration variables
by a replica index $a=1,\ldots,n$. This gives
\begin{equation}
    \begin{aligned}
        P_{\mathrm{pred}}(\bm x_0\mid\mathcal D)^n
        &=\left[ \int d\bm A\int\!\left(\prod_{t=1}^L d\bm x_t\right)
        P_L(\bm x_L)\left(\prod_{t=1}^L P(\bm x_{t-1}\mid\bm x_t,\bm A)\right)
        P_{\mathrm{pos}}(\bm A\mid\mathcal D)\right]^n\\
        &=\int\!\left(\prod_{a=1}^n d\bm A^a\right)
        \int\!\left(\prod_{a=1}^n\prod_{t=1}^L d\bm x_t^a\right)
        \left(\prod_{a=1}^n P_L(\bm x_L^a)\right)\\
        &\qquad{}\times \left[\prod_{a=1}^n\prod_{t=1}^L
        P(\bm x_{t-1}^a\mid\bm x_t^a,\bm A^a)\right]
        \left[\prod_{a=1}^n P_{\mathrm{pos}}(\bm A^a\mid\mathcal D)\right].
    \end{aligned}
    \label{eq n replicate Ppred}
\end{equation}
Each replica in Eq.~\eqref{eq n replicate Ppred} has one parameter
matrix $\bm A^a$ and one reverse diffusion path
$\{\bm x_t^a\}_{t=1}^L$. In the model distribution
$P_0(\bm x_0\mid\bm A)$, the parameters remain fixed throughout
reverse diffusion. Thus all $L$ transition densities in replica $a$
contain the same $\bm A^a$. Their normalization factors
$[2\pi(1-\alpha_t)]^{-N/2}$ depend on neither $\bm A^a$ nor
$\bm x_t^a$, so normalization at each step requires no additional
replicas.

In Eq.~\eqref{eq replica limit G App}, the predictive density is
raised to the $n$th power for a single unseen observation before averaging
over $q$. Accordingly, $\bm x_0^a=\bm x_0$ for every replica in
Eq.~\eqref{eq n replicate Ppred}. Only the transitions at $t=1$
depend on $\bm x_0$. They enter the quenched average through
\begin{equation*}
    \int d\bm x_0\,q(\bm x_0) \prod_{a=1}^n P(\bm x_0\mid\bm x_1^a,\bm A^a).
\end{equation*}
The integrals factorize over replicas at fixed $\bm x_0$.
Averaging over the shared observation couples them.

If we integrated over the paths first in
Eq.~\eqref{eq n replicate Ppred}, the covariance of the model
distribution would depend on $\bm A^a$ in a way that precludes
Gaussian integration over $\bm A^a$. We therefore express each
transition density as a Fourier integral and integrate first over
$\bm A^a$, then over $\{\bm x_t^a\}_{t=1}^L$, and finally over
$\bm x_0$.

The reverse transition has the same Gaussian form in every
replica. In general, the score model specifies the mean and
variance. Here the covariance is fixed and only the mean
$\bm\mu_{\bm A^a}(\bm x_t^a,t)$ is learned. For replica $a$,
the transition density is
\begin{equation}
    P(\bm x_{t-1}^a\mid\bm x_t^a,\bm A^a)
    =\mathcal N\bigl(\bm\mu_{\bm A^a}(\bm x_t^a,t),(1-\alpha_t)\bm I\bigr).
\end{equation}
The DDPM expression for the mean in terms of the score model is
\begin{equation}
    \bm\mu_{\bm A^a}(\bm x_t^a,t) =\frac{\bm x_t^a+(1-\alpha_t)\bm s_{\bm A^a}(\bm x_t^a,t)}
    {\sqrt{\alpha_t}}.
\end{equation}
Suppressing the replica index and setting
$b_t=(1-\alpha_t)/(S_t\sqrt{\alpha_t})$ for $t=1,\ldots,L$ gives
\begin{equation}
    P(\bm x_{t-1}\mid\bm x_t,\bm A) =\frac{1}{[2\pi(1-\alpha_t)]^{N/2}}
    \exp\!\left[-\frac{\bigl\lVert\bm x_{t-1}-\bm x_t/\sqrt{\alpha_t}
    +b_t\bm A\bm x_t\bigr\rVert_2^2}{2(1-\alpha_t)}\right].
    \label{eq Prev before HS}
\end{equation}
If this expression were substituted directly into
Eq.~\eqref{eq n replicate Ppred}, the quadratic term in
$\bm A^a$ would complicate the path dependence of the result
after integration over $\bm A^a$.
The multivariate Hubbard--Stratonovich transformation makes
the exponent linear in $\bm A$. For a scalar $a>0$ and a real
symmetric positive definite matrix $\bm M$, the identity reads
\begin{equation}
    e^{-\frac{1}{2a}\bm x^\top\bm M\bm x} =\frac{a^{N/2}}{(2\pi)^{N/2}\sqrt{\det\bm M}}
    \int_{\mathbb R^N}d\widetilde{\bm x}\,
    e^{-\frac{a}{2}\widetilde{\bm x}^\top\bm M^{-1}\widetilde{\bm x}
    +\mathrm i\widetilde{\bm x}^\top\bm x},
\end{equation}
where $\mathrm i=\sqrt{-1}$. Applying this identity to
Eq.~\eqref{eq Prev before HS} with conjugate variable
$\widetilde{\bm x}_t$ gives
\begin{equation}
    P(\bm x_{t-1}\mid\bm x_t,\bm A) =\int\frac{d\widetilde{\bm x}_t}{(2\pi)^N}
    \exp\!\left[-\frac{1-\alpha_t}{2}\widetilde{\bm x}_t^\top
    \widetilde{\bm x}_t+\mathrm i\widetilde{\bm x}_t^\top
    \left(\bm x_{t-1}-\frac{\bm x_t}{\sqrt{\alpha_t}}+b_t\bm A\bm x_t\right)\right].
    \label{eq Prev after HS}
\end{equation}
We now restore the replica index $a$ and substitute
Eq.~\eqref{eq Prev after HS} and the expressions for $P_L(\bm x_L)$
and $P_{\mathrm{pos}}(\bm A\mid\mathcal D)$ into
Eq.~\eqref{eq n replicate Ppred}. Collecting all factors
that depend on the parameter matrices in the last line gives
\begin{equation}
    \begin{aligned}
        &P_{\mathrm{pred}}(\bm x_0\mid\mathcal D)^n = \int\!\left(
        \prod_{a=1}^{n}\prod_{t=1}^{L} d\bm x_t^a\right)
        \frac{e^{-\frac{1}{2}\sum_{a}\lVert\bm x_L^a\rVert_2^2}}{(2\pi)^{nN/2}}
        \bigl(\mathcal Z_{\beta}(\mathcal D)\bigr)^{-n}\\
        &\qquad{}\times \int\!\left( \prod_{a=1}^{n}\prod_{t=1}^{L}
        \frac{d\widetilde{\bm x}_t^a}{(2\pi)^N}\right) e^{ -\frac12\sum_{a}\sum_t (1-\alpha_t)
        (\widetilde{\bm x}_t^a)^\top \widetilde{\bm x}_t^a +\mathrm i\sum_{a}\sum_t
        (\widetilde{\bm x}_t^a)^\top \left( \bm x_{t-1}^a -\frac{\bm x_t^a}{\sqrt{\alpha_t}}
        \right) }\\
        &\qquad\qquad{}\times \int\!\left( \prod_{a=1}^{n}d\bm A^a\right) e^{
        \mathrm i\sum_{a}\sum_t b_t(\widetilde{\bm x}_t^a)^\top \bm A^a\bm x_t^a
        -N\beta\sum_{a} \mathcal L(\bm A^a,\mathcal D) }.\label{eq Pred before A integral}
    \end{aligned}
\end{equation}
Denote the integral in the last line by $I$. Substituting
Eq.~\eqref{eq loss func like micro energy} for
$\mathcal L(\bm A^a,\mathcal D)$ and using the identity
$\bm x^\top\bm M\bm y=\operatorname{Tr}(\bm y\bm x^\top\bm M)$
for $(\widetilde{\bm x}_t^a)^\top\bm A^a\bm x_t^a$ gives the
coefficient matrix of the linear term in $\bm A^a$,
\begin{equation*}
    \bm H^a=2N\beta\gamma\bm I
    +\mathrm i\sum_{t=1}^{L}b_t\widetilde{\bm x}_t^a(\bm x_t^a)^\top.
\end{equation*}
The integral then takes the form
\begin{equation}
    I=e^{-nN^2\beta}\int\!\left(\prod_{a=1}^n d\bm A^a\right) \exp\!\left[\sum_{a=1}^n\left\{
    -N\beta\operatorname{Tr}\!\left(\bm A^a\bm K_{\mathcal D}(\bm A^a)^\top\right)
    +\operatorname{Tr}\!\left((\bm H^a)^\top\bm A^a\right)\right\}\right].
    \label{eq A integral part}
\end{equation}
For each replica, Eq.~\eqref{eq A integral part} is the Gaussian
matrix integral of Appendix~\ref{app:B}. Expanding the traces by
rows gives an independent $N$-dimensional Gaussian integral for
each row $\bm a_i^a$ of $\bm A^a$. With
$\bm h_i^a=2N\beta\gamma\bm e_i^\top+
\mathrm i\sum_{t=1}^L b_t\widetilde{x}_{ti}^a(\bm x_t^a)^\top$
denoting row $i$ of $\bm H^a$, the result is
\begin{align}
    I
    &=
    e^{-nN^2\beta} \left( \frac{\pi}{N\beta}\right)^{nN^{2}/2} (\det (\bm K_{\mathcal D}))^{-nN/2}
    \exp \Biggl(\frac{1}{4N\beta}\sum_{a=1}^n\sum_{i=1}^N\bm h_{i}^{a} \bm K_{\mathcal D}^{-1}(\bm h_i^a)^\top
    \Biggr)\label{eq I after A integral}\\
    &= \left( \mathcal Z_{\beta}(\mathcal D)\right)^n \exp \Biggl[ \sum_{a=1}^n \Biggl\{
    \mathrm i\gamma \sum_{t=1}^L b_t (\widetilde{\bm x}_t^a)^{\top} \bm K_{\mathcal D}^{-1}\bm x_t^a
    \notag\\
    &\qquad{}-\frac{1}{4N\beta}\sum_{t,s=1}^{L} b_t b_s
    (\widetilde{\bm x}_t^a)^{\top}\widetilde{\bm x}_s^a \Bigl(
    (\bm x_{t}^{a})^{\top} \bm K_{\mathcal D}^{-1} \bm x_{s}^{a} \Bigr) \Biggr\}
    \Biggr].\label{eq I after hi expansion}
\end{align}
Equation~\eqref{eq I after hi expansion} follows from
Eq.~\eqref{eq I after A integral} by expanding the quadratic form
in $\bm h_i^a$ and using Eq.~\eqref{eq LPF} for
$\mathcal Z_\beta(\mathcal D)$. Substituting
Eq.~\eqref{eq I after hi expansion} into the last line of
Eq.~\eqref{eq Pred before A integral} cancels the factors of
$\mathcal Z_\beta(\mathcal D)^n$ and gives
\begin{equation}
    \begin{aligned}
        &P_{\mathrm{pred}}(\bm x_0\mid\mathcal D)^n = \int\!\left(
        \prod_{a=1}^{n}\prod_{t=1}^{L} d\bm x_t^a\right)
        \frac{e^{-\frac{1}{2}\sum_{a}\lVert\bm x_L^a\rVert_2^2}}{(2\pi)^{nN/2}} \int\!\left(
        \prod_{a=1}^{n}\prod_{t=1}^{L} \frac{d\widetilde{\bm x}_t^a}{(2\pi)^N}\right)\\
        &\qquad\times \exp \Biggl[ \sum_{a=1}^{n}\sum_{t=1}^L (\widetilde{\bm x}_t^a)^\top
        \Biggl\{ -\frac{1-\alpha_t}{2} \widetilde{\bm x}_{t}^a + \mathrm i\Biggl(
        \bm x_{t-1}^a - \frac{\bm x_{t}^{a}}{\sqrt{\alpha_t}} + \gamma b_t \bm K_{\mathcal D}^{-1}\bm x_{t}^a
        \Biggr) \Biggr\} \Biggr]\\
        &\qquad\qquad\times \exp \Biggl[ -\frac{1}{4N\beta} \sum_{a=1}^n \sum_{t,s=1}^L b_t b_s
        (\widetilde{\bm x}_t^a)^\top \widetilde{\bm x}_s^a \Biggl( (\bm x_t^a)^\top \bm K_{\mathcal D}^{-1}\bm x_{s}^{a} \Biggr)
        \Biggr].\label{eq n replicated Ppred after A integral}
    \end{aligned}
\end{equation}

\subsection{Time correlations and integration over paths}
\label{app:C2}

The last line of Eq.~\eqref{eq n replicated Ppred after A integral}
is quartic in the path variables $\{\bm x_t^a\}_{t=1}^L$ and
their conjugates $\{\widetilde{\bm x}_t^a\}_{t=1}^L$. To decouple
them, we introduce an order parameter for the correlation between
times $t$ and $s$ in replica $a$,
\begin{equation}
    C_{ts}^a=\frac{1}{N}(\bm x_t^a)^\top\bm K_{\mathcal D}^{-1}\bm x_s^a
    \label{eq def time correlation order parameter}
\end{equation}
for $t,s=1,\ldots,L$ and $a=1,\ldots,n$.
Let $\bm C^a\in\mathbb R^{L\times L}$ have entries $C_{ts}^a$.
At fixed $\bm C^a$, the exponent is quadratic in the conjugate
variables. We temporarily suppress the replica index and write the
contribution of one replica to the exponent in the last two
lines of Eq.~\eqref{eq n replicated Ppred after A integral} as
\begin{align}
    \mathcal E
    &=-\sum_{t=1}^L\frac{1-\alpha_t}{2} \widetilde{\bm x}_t^\top\widetilde{\bm x}_t
    +\mathrm i\sum_{t=1}^L\widetilde{\bm x}_t^\top
    \left(\bm x_{t-1}-\frac{\bm x_t}{\sqrt{\alpha_t}}
    +\gamma b_t\bm K_{\mathcal D}^{-1}\bm x_t\right)
    -\frac{1}{4\beta}\sum_{t,s=1}^L b_tb_s C_{ts} \widetilde{\bm x}_t^\top\widetilde{\bm x}_s\\
    &=-\frac{1}{2}\sum_{t,s=1}^L V_{ts}(\bm C) \widetilde{\bm x}_t^\top\widetilde{\bm x}_s
    +\mathrm i\sum_{t=1}^L \widetilde{\bm x}_t^\top\bm g_t,
    \label{eq before x_tilde integral}
\end{align}
where, for $t,s=1,\ldots,L$,
\begin{align}
    V_{ts}(\bm C)&=(1-\alpha_t)\delta_{ts} +\frac{b_tb_s}{2\beta}C_{ts},\label{eq def Vts}\\
    \bm g_t&=\bm x_{t-1}-\frac{\bm x_t}{\sqrt{\alpha_t}}
    +\gamma b_t\bm K_{\mathcal D}^{-1}\bm x_t.
    \label{eq def gt}
\end{align}
Let $\bm V(\bm C)$ be the $L\times L$ matrix with entries
$V_{ts}(\bm C)$. For each coordinate $i$, we collect the values
at all $L$ times into the vectors
\begin{align*}
    \widetilde{\bm x}_i
    &=(\widetilde x_{1i},\widetilde x_{2i},\ldots,\widetilde x_{Li})^\top \in\mathbb R^L,\\
    \bm g_i&=(g_{1i},g_{2i},\ldots,g_{Li})^\top\in\mathbb R^L.
\end{align*}
Writing the dimensions of the integration measures explicitly gives
\begin{equation*}
    \prod_{t=1}^L\frac{d^N\widetilde{\bm x}_t}{(2\pi)^N}
    =\prod_{i=1}^N\frac{d^L\widetilde{\bm x}_i}{(2\pi)^L}.
\end{equation*}
Grouping variables by coordinate keeps all temporal correlations
within each $L$-dimensional integral. The integrals over different
coordinates are then independent. The integral over the conjugate
variables for one replica in
Eq.~\eqref{eq n replicated Ppred after A integral} becomes
\begin{align}
    \mathcal I_{\widetilde x}
    &=\int \prod_{t=1}^L \frac{d^{N} \widetilde{\bm x}_t}{(2\pi)^N}
    \exp \Biggl(-\frac{1}{2}\sum_{t,s=1}^L V_{ts}(\bm C)(\widetilde{\bm x}_{t})^{\top}\widetilde{\bm x}_{s} + \mathrm i\sum_{t=1}^L (\widetilde{\bm x}_{t})^{\top} \bm g_{t}
    \Biggr)\label{eq x tilde integral line 1}\\
    &=\int \prod_{i=1}^N \frac{d^{L} \widetilde{\bm x}_i}{(2\pi)^L}
    \exp \Biggl[\sum_{i=1}^N \Biggl(
    -\frac{1}{2} (\widetilde{\bm x}_{i})^\top \bm V(\bm C) \widetilde{\bm x}_{i} + \mathrm i \bm g_{i}^{\top} \widetilde{\bm x}_{i}
    \Biggr) \Biggr]\label{eq x tilde integral line 2}\\
    &= \prod_{i=1}^N \Biggl(
    \frac{1}{(2\pi)^{L/2} \sqrt{\det(\bm V(\bm C))}} \exp \Biggl[-\frac{1}{2} \bm g_{i}^\top \bm V(\bm C)^{-1} \bm g_{i} \Biggr]
    \Biggr)\label{eq x tilde integral line 3}\\
    &= \frac{1}{(2\pi)^{NL/2} (\det(\bm V(\bm C)))^{N/2}}
    \exp \Biggl[-\frac{1}{2} \sum_{i=1}^N \bm g_{i}^\top \bm V(\bm C)^{-1} \bm g_{i} \Biggr]\label{eq x tilde integral line 4}\\
    &= \frac{1}{(2\pi)^{NL/2} (\det(\bm V(\bm C)))^{N/2}}
    \exp \Biggl[-\frac{1}{2} \sum_{t,s=1}^L [\bm V(\bm C)^{-1}]_{ts} \bm g_{t}^{\top} \bm g_{s}\Biggr].\label{eq x tilde integral line 5}
\end{align}
The step from Eq.~\eqref{eq x tilde integral line 2} to
Eq.~\eqref{eq x tilde integral line 3} evaluates one
$L$-dimensional Gaussian integral for each $i$.

Hereafter $\doteq$ denotes equality to leading exponential order
in $N$. For each replica, the Fourier representation of the delta
functions enforcing Eq.~\eqref{eq def time correlation order parameter}
gives
\begin{equation}
    1\doteq\int\!\left(\prod_{t\le s}dC_{ts}^a\,d\widetilde C_{ts}^a\right)
    \exp\!\left[\sum_{t\le s}\widetilde C_{ts}^a
    \left(NC_{ts}^a-(\bm x_t^a)^\top\bm K_{\mathcal D}^{-1}\bm x_s^a\right)\right].
\end{equation}
The conjugate variables $\widetilde C_{ts}^a$ absorb the imaginary
unit and are integrated along the imaginary axis.
Substituting this representation and
Eq.~\eqref{eq x tilde integral line 5} into
Eq.~\eqref{eq n replicated Ppred after A integral} gives
\begin{align}
    &P_{\mathrm{pred}}(\bm x_0\mid\mathcal D)^n\notag\\
    &\quad\doteq \int\!\left( \prod_{a=1}^{n}\prod_{t=1}^{L} d\bm x_t^a\right)
    \frac{e^{-\frac{1}{2}\sum_{a}\lVert\bm x_L^a\rVert_2^2}}{(2\pi)^{nN/2}}\notag\\
    &\qquad\times \int\!\left( \prod_{a=1}^{n}\prod_{t\le s} d C_{ts}^a d \widetilde{C}_{ts}^a
    \right) \exp\Biggl[ \sum_{a=1}^n \sum_{t\le s} \widetilde{C}_{ts}^a(NC_{ts}^a
    -(\bm x_t^a)^\top\bm K_{\mathcal D}^{-1} \bm x_{s}^a) \Biggr]\notag\\
    &\qquad\qquad\times
    \left[\prod_{a=1}^n \frac{1}{(2\pi)^{NL/2} (\det(\bm V(\bm C^a)))^{N/2}}\right] \exp\Biggl[
    -\frac{1}{2}\sum_{a=1}^n\sum_{t,s=1}^{L}[\bm V(\bm C^a)^{-1}]_{ts} (\bm g_t^a)^\top\bm g_{s}^a
    \Biggr]\\
    &\quad= (2\pi)^{-nN(L+1)/2} \int\!\left( \prod_{a=1}^{n}\prod_{t=1}^{L} d\bm x_t^a\right)
    e^{-\frac{1}{2}\sum_{a}\lVert\bm x_L^a\rVert_2^2}\notag\\*
    &\qquad\times \int\!\left( \prod_{a=1}^{n}\prod_{t\le s} d C_{ts}^a d \widetilde{C}_{ts}^a
    \right) \exp \Biggl[ \sum_{a=1}^n \Biggl\{ \sum_{t\le s} \widetilde{C}_{ts}^a(NC_{ts}^a
    -(\bm x_t^a)^\top\bm K_{\mathcal D}^{-1} \bm x_{s}^a)\notag\\*
    &\qquad\qquad
    -\frac{1}{2}\sum_{t,s=1}^{L}[\bm V(\bm C^a)^{-1}]_{ts} (\bm g_t^a)^\top\bm g_{s}^a
    -\frac{N}{2}\log\det(\bm V(\bm C^a)) \Biggr\}
    \Biggr].\label{eq Ppred after x tilde integral}
\end{align}
Restoring the replica index in Eqs.~\eqref{eq def Vts} and
\eqref{eq def gt} gives the entries of the $L\times L$ matrix
$\bm V(\bm C^a)$ and the vector $\bm g_t^a$,
\begin{align*}
    V_{ts}(\bm C^a)&=(1-\alpha_t)\delta_{ts}+\frac{b_tb_s}{2\beta}C_{ts}^a,\\
    \bm g_t^a&=\bm x_{t-1}^a-\frac{\bm x_t^a}{\sqrt{\alpha_t}}
    +\gamma b_t\bm K_{\mathcal D}^{-1}\bm x_t^a.
\end{align*}
The saddle-point calculation takes $N\to\infty$ at fixed $L$.
The normalization factors in the Fourier representation of the
delta functions are therefore negligible at leading exponential order.

We next integrate over the path
$\{\bm x_t\}_{t=1}^L$, again suppressing the replica index.
Terms such as $\bm x_t^\top\bm K_{\mathcal D}^{-1}\bm x_s$ in
Eq.~\eqref{eq Ppred after x tilde integral} couple different
coordinates. To recover the factorization used above, we rotate
$\bm x_t$ and $\bm g_t$ into the eigenbasis of $\bm K_{\mathcal D}$.
Since $\hat{\bm C}_{\mathcal D}$ is the empirical covariance
matrix of the training data,
$\bm K_{\mathcal D}=k_1\hat{\bm C}_{\mathcal D}+k_2\bm I$
is real and symmetric. An orthogonal matrix $\bm U$ thus gives
\begin{equation}
    \bm K_{\mathcal D}=\bm U\operatorname{diag}(\kappa_1,\ldots,\kappa_N)\bm U^\top,
\end{equation}
where $\kappa_1,\ldots,\kappa_N$ are the eigenvalues of
$\bm K_{\mathcal D}$ in the order shown. Define
\begin{align}
    \bm u_t&=\bm U^\top\bm x_t,\qquad t=0,\ldots,L,\\
    \bm v_t&=\bm U^\top\bm g_t,\qquad t=1,\ldots,L.
\end{align}
Orthogonality, $\bm U^\top\bm U=\bm I$, implies
$\lVert\bm x_L\rVert_2^2=\lVert\bm u_L\rVert_2^2$ and
$\bm g_t^\top\bm g_s=\bm v_t^\top\bm v_s$. Moreover,
\begin{align*}
    \bm K_{\mathcal D}^{-1}
    &=\bm U\operatorname{diag}(\kappa_1^{-1},\ldots,\kappa_N^{-1})\bm U^\top,\\
    \bm x_t^\top\bm K_{\mathcal D}^{-1}\bm x_s
    &=\sum_{i=1}^N\frac{u_{ti}u_{si}}{\kappa_i}.
\end{align*}
The rotation preserves the integration measure. With
$\bm x_0=\bm U\bm u_0$ and the replica indices restored, the
predictive density satisfies
\begin{align}
    &P_{\mathrm{pred}}(\bm x_0\mid\mathcal D)^n = P_{\mathrm{pred}}(\bm U\bm u_0\mid\mathcal D)^n\\
    &\quad\doteq (2\pi)^{-nN(L+1)/2} \int\!\left( \prod_{a=1}^{n}\prod_{t=1}^{L} d\bm u_t^a
    \right) e^{-\frac{1}{2}\sum_{a}\lVert\bm u_L^a\rVert_2^2}\notag\\
    &\qquad\times \int\!\left( \prod_{a=1}^{n}\prod_{t\le s} d C_{ts}^a d \widetilde{C}_{ts}^a
    \right) \exp \Biggl[ N \sum_{a=1}^n \Biggl\{ \sum_{t\le s} \widetilde{C}_{ts}^a \Bigl(
    C_{ts}^a - \frac{1}{N}\sum_{i=1}^{N} \frac{u_{ti}^a u_{si}^a}{\kappa_i} \Bigr)\notag\\
    &\qquad\qquad
    -\frac{1}{2N}\sum_{t,s=1}^{L}[\bm V(\bm C^a)^{-1}]_{ts} (\bm v_t^a)^\top\bm v_{s}^a
    -\frac{1}{2}\log\det(\bm V(\bm C^a)) \Biggr\} \Biggr].
\end{align}
As for the conjugate variables, each path integral now factors
into independent Gaussian integrals, one for each coordinate.
To see this, we collect the time series for each $i=1,\ldots,N$
into two vectors,
\begin{align*}
    \bm u_i&=(u_{1i},u_{2i},\ldots,u_{Li})^\top\in\mathbb R^L,\\
    \bm v_i&=(v_{1i},v_{2i},\ldots,v_{Li})^\top\in\mathbb R^L.
\end{align*}
To express $\bm v_i$ in terms of $\bm u_i$, set
$f_{ti}=1/\sqrt{\alpha_t}-\gamma b_t/\kappa_i$.
Let $\bm e_1=(1,0,\ldots,0)^\top$ and
$\bm e_L=(0,\ldots,0,1)^\top$ be the first and last standard
basis vectors in $\mathbb R^L$, and define the $L\times L$ matrix
\begin{equation}
    \bm B_i =
    \begin{pmatrix}
        -f_{1i} & 0 & \cdots & \cdots & 0 \\
        1 & -f_{2i} & \ddots & & \vdots \\
        0 & \ddots & \ddots & \ddots & \vdots \\
        \vdots & \ddots & 1 & -f_{L-1,i} & 0 \\
        0 & \cdots & 0 & 1 & -f_{Li}
    \end{pmatrix}.
\end{equation}
Then, for every $i$,
\begin{equation}
    \bm v_i = \bm e_{1} u_{0i} + \bm B_{i} \bm u_i.\label{eq def vi}
\end{equation}
Extending $\widetilde C_{ts}^a$ by symmetry,
$\widetilde C_{st}^a=\widetilde C_{ts}^a$, allows the sum over
$t\le s$ to be written as a sum over all $t,s$. Each diagonal
entry must still be counted only once. For each replica,
\begin{align*}
    \lVert\bm u_L^a\rVert_2^2
    &=\sum_{i=1}^N(\bm u_i^a)^\top\bm e_L\bm e_L^\top\bm u_i^a,\\
    \frac12\sum_{t,s=1}^L[\bm V(\bm C^a)^{-1}]_{ts} (\bm v_t^a)^\top\bm v_s^a
    &=\frac12\sum_{i=1}^N(\bm v_i^a)^\top\bm V(\bm C^a)^{-1}\bm v_i^a.
\end{align*}
These identities give
\begin{align}
    &P_{\mathrm{pred}}(\bm x_0\mid\mathcal D)^n = P_{\mathrm{pred}}(\bm U\bm u_0\mid\mathcal D)^n\\
    &\quad\doteq (2\pi)^{-nN(L+1)/2} \int\!\left(
    \prod_{a=1}^{n}\prod_{t\le s} d C_{ts}^a d \widetilde{C}_{ts}^a\right) \exp \Biggl[ N
    \sum_{a=1}^n \Biggl( \sum_{t\le s} \widetilde{C}_{ts}^a C_{ts}^a -
    \frac{1}{2}\log \det(\bm V(\bm C^a)) \Biggr) \Biggr]\notag\\
    &\qquad\times \int\!\left( \prod_{a=1}^{n}\prod_{t=1}^{L} d\bm u_t^a\right) \exp \Biggl[
    -\frac{1}{2}\sum_{a=1}^{n}\sum_{i=1}^{N} \Biggl(
    (\bm v_{i}^{a})^{\top} \bm V(\bm C^a)^{-1}\bm v_{i}^{a}\notag\\
    &\qquad\qquad{}+
    \sum_{t,s=1}^{L}(1+\delta_{ts})\widetilde{C}_{ts}^a\frac{u_{ti}^a u_{si}^a}{\kappa_i} +
    (\bm u_{i}^{a})^{\top} \bm e_{L} \bm e_{L}^{\top} \bm u_{i}^{a} \Biggr)
    \Biggr].\label{eq n replicated Ppred before ui integral}
\end{align}
As in Eqs.~\eqref{eq x tilde integral line 1}--\eqref{eq x tilde integral line 5},
we regroup the integration variables according to
$\prod_{t=1}^L d^N\bm u_t=\prod_{i=1}^N d^L\bm u_i$.
Define the matrix $\bm J_i$ and the vector $\bm w_i^a$ by
\begin{align}
    [\bm J_i(\bm C^a,\widetilde{\bm C}^a)]_{ts}
    &=[\bm B_i^\top\bm V(\bm C^a)^{-1}\bm B_i]_{ts} +\delta_{tL}\delta_{sL}
    +\frac{1+\delta_{ts}}{\kappa_i}\widetilde C_{ts}^a,
    \label{eq def Ji}\\
    \bm w_i^a&=\bm B_i^\top\bm V(\bm C^a)^{-1}\bm e_1.
\end{align}
Suppressing the replica index again, the path integral for a
single replica in Eq.~\eqref{eq n replicated Ppred before ui integral} is
\begin{align}
    \mathcal I_u
    &= \int \prod_{i=1}^{N} d \bm u_{i} \exp \Biggl[ -\sum_{i=1}^{N} \Biggl(
    \frac{1}{2} \bm u_{i}^{\top} \bm B_{i}^{\top} \bm V(\bm C)^{-1} \bm B_{i} \bm u_{i}
    + u_{0i}\bm u_{i}^{\top} \bm B_{i}^{\top} \bm V(\bm C)^{-1} \bm e_{1}\notag\\
    &\qquad{}+\frac{1}{2}u_{0i}^{2} \bm e_{1}^{\top} \bm V(\bm C)^{-1} \bm e_{1} +
    \frac{1}{2}\sum_{t,s=1}^{L} (1+\delta_{ts})\widetilde{C}_{ts} \frac{u_{ti}u_{si}}{\kappa_{i}}
    +\frac{1}{2} \bm u_{i}^{\top} \bm e_{L} \bm e_{L}^{\top} \bm u_{i} \Biggr)
    \Biggr]\label{eq ui integral line 1}\\
    &= \exp\Biggl[
    -\frac{1}{2}\sum_{i=1}^{N}u_{0i}^{2} \bm e_{1}^{\top} \bm V(\bm C)^{-1} \bm e_{1}
    \Biggr]\notag\\
    &\quad{}\times\prod_{i=1}^{N} \Biggl(\int d\bm u_i\, \exp \Biggl[
    -\frac{1}{2}\bm u_{i}^{\top} \bm J_i(\bm C,\widetilde{\bm C}) \bm u_{i} - u_{0i} \bm w_{i}^{\top} \bm u_{i}
    \Biggr] \Biggr)\label{eq ui integral line 2}\\
    &= \exp\Biggl[
    -\frac{1}{2}\sum_{i=1}^{N}u_{0i}^{2} \bm e_{1}^{\top} \bm V(\bm C)^{-1} \bm e_{1}
    \Biggr]\notag\\
    &\quad{}\times\prod_{i=1}^N \Biggl(
    \frac{(2\pi)^{L/2}}{\sqrt{\det(\bm J_i(\bm C,\widetilde{\bm C}))}} \exp \Biggl[
    \frac{1}{2} u_{0i}^{2} \bm w_{i}^{\top} \bm J_i(\bm C,\widetilde{\bm C})^{-1} \bm w_{i}
    \Biggr] \Biggr)\label{eq ui integral line 3}\\
    &= \exp \Biggl[
    \frac{NL}{2}\log (2\pi) - \frac{1}{2}\sum_{i=1}^{N} \log \det(\bm J_i(\bm C,\widetilde{\bm C})) \notag\\
    &\quad - \frac{1}{2} \sum_{i=1}^N u_{0i}^2
    \Bigl(\bm e_{1}^{\top} \bm V(\bm C)^{-1} \bm e_{1} - \bm w_{i}^{\top} \bm J_i(\bm C,\widetilde{\bm C})^{-1}\bm w_{i}
    \Bigr) \Biggr].\label{eq ui integral line 4}
\end{align}
The step from Eq.~\eqref{eq ui integral line 2} to
Eq.~\eqref{eq ui integral line 3} evaluates the independent
$L$-dimensional Gaussian integrals.
Restoring the replica index, denote the coefficient of
$-u_{0i}^2/2$ for $i=1,\ldots,N$ and $a=1,\ldots,n$ by
\begin{equation}
    z_i(\bm C^a,\widetilde{\bm C}^a) =\bm e_1^\top\bm V(\bm C^a)^{-1}\bm e_1
    -(\bm w_i^a)^\top\bm J_i(\bm C^a,\widetilde{\bm C}^a)^{-1}\bm w_i^a.
    \label{eq def zi}
\end{equation}
Substitution of Eq.~\eqref{eq ui integral line 4} into
Eq.~\eqref{eq n replicated Ppred before ui integral} yields
\begin{align}
    &P_{\mathrm{pred}}(\bm x_0\mid\mathcal D)^n = P_{\mathrm{pred}}(\bm U\bm u_0\mid\mathcal D)^n\notag\\
    &\quad\doteq \int \prod_{a=1}^{n}\prod_{t\leq s}d C_{ts}^{a} d \widetilde{C}_{ts}^{a}
    \exp \Biggl[ -\frac{nN}{2} \log(2\pi) + \sum_{a=1}^{n}\Biggl(
    N\sum_{t\leq s} \widetilde{C}_{ts}^{a} C_{ts}^a -\frac{N}{2} \log \det (\bm V(\bm C^a))\notag\\
    &\qquad
    - \frac{1}{2} \sum_{i=1}^{N} \log \det (\bm J_i(\bm C^a,\widetilde{\bm C}^a)) -\frac{1}{2}\sum_{i=1}^N u_{0i}^2 z_i(\bm C^a,\widetilde{\bm C}^a)
    \Biggr) \Biggr].\label{eq n replicated Ppred after path integral}
\end{align}
This completes the integrations over $\bm A^a$ and the entire
path $\{\bm x_t^a\}_{t=1}^L$ for every replica. Only the integrals
over the order parameters $C_{ts}^a$ and their
conjugates $\widetilde C_{ts}^a$ remain. As in the standard replica
method, these integrals admit a saddle-point evaluation as
$N\to\infty$. In the rotated basis, the eigenvalues $\kappa_i^{-1}$ of
$\bm K_{\mathcal D}^{-1}$ carry all the training-set dependence
in Eq.~\eqref{eq def time correlation order parameter}.

\subsection{Replica symmetry ansatz}
\label{app:C3}

Before evaluating the integrals over $C_{ts}^a$ and
$\widetilde C_{ts}^a$ by the saddle-point method, we average over
the unseen observation $\bm x_0$. The centered isotropic Gaussian distribution is
invariant under rotations, so $\bm u_0$ has the same distribution
$\mathcal N(\bm 0,\sigma_0^2\bm I)$ as $\bm x_0$. Only the last term
in the exponent of Eq.~\eqref{eq n replicated Ppred after path integral}
depends on $\bm u_0$. Gaussian integration gives
\begin{align}
    &\mathbb E_{\mathrm{true}}\!\left[P_{\mathrm{pred}}(\bm x_0\mid\mathcal D)^n\right]\notag\\
    &\quad\doteq \int \prod_{a=1}^{n}\prod_{t\leq s}d C_{ts}^{a} d \widetilde{C}_{ts}^{a}
    \exp \Biggl[ -\frac{nN}{2} \log(2\pi) + \sum_{a=1}^{n}\Biggl(N
    \sum_{t\leq s} \widetilde{C}_{ts}^{a} C_{ts}^a \notag\\
    &\qquad- \frac{N}{2} \log \det (\bm V(\bm C^a))
    - \frac{1}{2} \sum_{i=1}^{N} \log \det (\bm J_i(\bm C^a,\widetilde{\bm C}^a))
    \Biggr)\notag\\
    &\quad -\frac{1}{2}\sum_{i=1}^N \log\left(1+\sigma_{0}^2\sum_{a=1}^n z_i(\bm C^a,\widetilde{\bm C}^a)\right)
    \Biggr].
\end{align}
Define $S$ as a function of the order parameters
$\{C_{ts}^a,\widetilde C_{ts}^a\}_{a=1}^n$ for all pairs of times
$t,s=1,\ldots,L$ by
\begin{align}
    S &= -\frac{n}{2} \log (2\pi) + \sum_{a=1}^{n} \sum_{t\le s} \widetilde{C}_{ts}^aC_{ts}^a - \frac{1}{2}\sum_{a=1}^{n} \log \det (\bm V(\bm C^a))\notag\\
    &\quad
    - \frac{1}{2N} \sum_{a=1}^{n} \sum_{i =1}^N \log \det (\bm J_i(\bm C^a,\widetilde{\bm C}^a)) -\frac{1}{2N}\sum_{i=1}^N \log \left( 1+\sigma_{0}^2\sum_{a=1}^n z_i(\bm C^a,\widetilde{\bm C}^a)\right).
\end{align}
The quenched average then takes the form
\begin{equation}
    \mathbb E_{\mathrm{true}}\!\left[P_{\mathrm{pred}}(\bm x_0\mid\mathcal D)^n\right]
    \doteq\int\!\left(\prod_{a=1}^n\prod_{t\le s}dC_{ts}^a\,d\widetilde C_{ts}^a\right) e^{NS}.
    \label{eq def S func}
\end{equation}
To close the saddle-point equations, we need to specify how
the matrices $\bm C^a$ and $\widetilde{\bm C}^a$ depend on the
replica index. We make the simplest assumption, replica symmetry
(RS), under which the order parameters are the same in every replica. For $a=1,\ldots,n$ and $t,s=1,\ldots,L$,
\begin{align}
    C_{ts}^{a} &= C_{ts},\\
    \widetilde{C}_{ts}^{a} &= \widetilde{C}_{ts}.
\end{align}
The quantities that depend on these order parameters likewise
become independent of $a$. For $i=1,\ldots,N$,
\begin{align}
    \bm V(\bm C^a)&=\bm V(\bm C),\\
    \bm J_i(\bm C^a,\widetilde{\bm C}^a)&=\bm J_i(\bm C,\widetilde{\bm C}),\\
    z_i(\bm C^a,\widetilde{\bm C}^a)&=z_i(\bm C,\widetilde{\bm C}).
\end{align}
Thus $S$ reduces to
\begin{equation}
    \begin{aligned}
        S_{\mathrm{RS}} &= -\frac{n}{2} \log (2\pi) + n \sum_{t\le s} \widetilde{C}_{ts}C_{ts} - \frac{n}{2}\log \det (\bm V(\bm C))\\
        &\quad - \frac{n}{2N} \sum_{i =1}^N \log \det (\bm J_i(\bm C,\widetilde{\bm C})) -\frac{1}{2N}\sum_{i=1}^N \log \left( 1+n\sigma_{0}^2 z_i(\bm C,\widetilde{\bm C})\right).
    \end{aligned}
\end{equation}
Let $\Phi_{\mathrm{RS}}$ be the coefficient of $n$ in the expansion
of $S_{\mathrm{RS}}$ about $n=0$. Near $n=0$, the saddle-point
condition for each $C_{ts}$ reads
\begin{equation}
    0=\frac{\partial S_{\mathrm{RS}}}{\partial C_{ts}}
    =n\frac{\partial\Phi_{\mathrm{RS}}}{\partial C_{ts}}+O(n^2).
    \label{eq S_RS expand}
\end{equation}
We assume that the saddle point approaches its limit smoothly as
$n\to0$. Dividing Eq.~\eqref{eq S_RS expand} by $n$ and taking this
limit reduces the saddle-point condition to stationarity of
$\Phi_{\mathrm{RS}}$. The same argument applies to variations in
$\widetilde C_{ts}$. Thus, to evaluate Eq.~\eqref{eq replica limit G App},
we first expand $S_{\mathrm{RS}}$ and then find the saddle
point of $\Phi_{\mathrm{RS}}$. The expansion is
\begin{equation}
    \begin{aligned}
        S_{\mathrm{RS}} &= -\frac{n}{2} \log (2\pi) + n \sum_{t\le s} \widetilde{C}_{ts}C_{ts} - \frac{n}{2}\log \det (\bm V(\bm C))\\
        &\quad - \frac{n}{2N} \sum_{i =1}^N \log \det (\bm J_i(\bm C,\widetilde{\bm C})) -\frac{n \sigma_{0}^2}{2N}\sum_{i=1}^N z_i(\bm C,\widetilde{\bm C}) + O(n^2),
    \end{aligned}
\end{equation}
which gives
\begin{equation}
    \begin{aligned}
        \Phi_{\mathrm{RS}} &= -\frac{1}{2} \log (2\pi) +  \sum_{t\le s} \widetilde{C}_{ts}C_{ts} - \frac{1}{2}\log \det (\bm V(\bm C))\\
        &\quad - \frac{1}{2N} \sum_{i =1}^N \log \det (\bm J_i(\bm C,\widetilde{\bm C})) -\frac{ \sigma_{0}^2}{2N}\sum_{i=1}^N z_i(\bm C,\widetilde{\bm C}).
    \end{aligned}
\end{equation}
Let $C_{ts}^*$ and $\widetilde C_{ts}^*$ be the saddle-point values
of the order parameters and $\bm C^*$ and $\widetilde{\bm C}^*$
the corresponding matrices. The Bayes generalization loss per
degree of freedom is then
\begin{align}
    g(\mathcal D) &= - \lim_{N\to \infty} \frac{1}{N} \lim_{n \rightarrow0} \frac{1}{n} \log\mathbb E_{\mathrm{true}}\!\left[P_{\mathrm{pred}}(\bm x_0\mid\mathcal D)^n\right]\\
    &= -\lim_{N\rightarrow\infty}\Phi_{\mathrm{RS}}(\bm C^*,\widetilde{\bm C}^*)\\
    &=
    \lim_{N\to\infty}\Biggl[\frac{1}{2}\log (2\pi)-\sum_{t\leq s}\widetilde C_{ts}^{*}C_{ts}^{*}+\frac{1}{2}\log\det\bigl(\bm V(\bm C^*)\bigr)\notag\\
    &\quad    +\frac{1}{2N}\sum_{i=1}^N\log\det\bigl(\bm J_i(\bm C^*,\widetilde{\bm C}^*)\bigr)
    +\frac{\sigma_0^2}{2N}\sum_{i=1}^N z_i(\bm C^*,\widetilde{\bm C}^*)\Biggr].
\end{align}

\subsection{Saddle-point equations}
\label{app:C4}

The function $\Phi_{\mathrm{RS}}$ derived in
Appendix~\ref{app:C3} determines the saddle-point equations
for the order parameters $C_{ts}$ and their
conjugates $\widetilde C_{ts}$. For brevity, the arguments
$\bm C$ and $\widetilde{\bm C}$ are suppressed below.

Both matrices are symmetric, so their entries with
$1\le t\le s\le L$ serve as independent variables. For $t<s$,
differentiation with respect to $C_{ts}$ includes the contribution
from $C_{st}=C_{ts}$. The same holds for $\widetilde C_{ts}$.
The saddle-point conditions are
\begin{align}
    \frac{\partial \Phi_{\mathrm{RS}}}{\partial C_{ts}} &= 0,\label{eq saddle condition C}\\
    \frac{\partial \Phi_{\mathrm{RS}}}{\partial \widetilde{C}_{ts}} &= 0.\label{eq saddle condition C tilde}
\end{align}
For a matrix $\bm M$ that depends on a scalar $u$, the calculation
uses the identities
\begin{align}
    \frac{\partial \log \det (\bm M)}{\partial u}
    &= \operatorname{Tr}\left(\bm M^{-1}\frac{\partial \bm M}{\partial u}\right),\\
    \frac{\partial \bm M^{-1}}{\partial u}
    &= -\bm M^{-1}\frac{\partial \bm M}{\partial u}\bm M^{-1}.
    \label{eq variation inverse matrix}
\end{align}

Consider first Eq.~\eqref{eq saddle condition C tilde}.
Of $\bm V$, $\bm J_i$, and $\bm w_i$, only $\bm J_i$ depends on
$\widetilde C_{ts}$. Let $\bm e_t$ be the $t$th standard basis
vector in $\mathbb R^L$. Equations~\eqref{eq def Ji},
\eqref{eq def zi}, and \eqref{eq variation inverse matrix} give
\begin{align}
    \frac{\partial \bm J_i}{\partial \widetilde{C}_{ts}}
    &= \frac{1}{\kappa_i} \left(\bm e_t\bm e_s^{\top}+\bm e_s\bm e_t^{\top}\right),\\
    \frac{\partial z_i}{\partial \widetilde{C}_{ts}}
    &= \bm w_i^{\top}\bm J_i^{-1} \frac{\partial \bm J_i}{\partial \widetilde{C}_{ts}}
    \bm J_i^{-1}\bm w_i.
\end{align}
Thus
\begin{align}
    \frac{\partial \Phi_{\mathrm{RS}}}{\partial \widetilde{C}_{ts}}
    &= C_{ts} -\frac{1}{2N}\sum_{i=1}^{N} \left\{ \operatorname{Tr}\left(\bm J_i^{-1}
    \frac{\partial \bm J_i}{\partial \widetilde{C}_{ts}}\right)
    +\sigma_0^2\frac{\partial z_i}{\partial \widetilde{C}_{ts}}\right\}\notag\\
    &= C_{ts} -\frac{1}{2N}\sum_{i=1}^{N} \operatorname{Tr}\Biggl[ \Bigl( \bm J_i^{-1}
    +\sigma_0^2\bm J_i^{-1}\bm w_i\bm w_i^{\top}\bm J_i^{-1} \Bigr)
    \frac{\partial \bm J_i}{\partial \widetilde{C}_{ts}} \Biggr]\notag\\
    &= C_{ts} -\frac{1}{N}\sum_{i=1}^{N}\frac{1}{\kappa_i} \Bigl[ \bm J_i^{-1}
    +\sigma_0^2\bm J_i^{-1}\bm w_i\bm w_i^{\top}\bm J_i^{-1} \Bigr]_{ts}.
\end{align}
The last equality follows from the identity
\begin{equation*}
    \operatorname{Tr}\Bigl[\bm M \left(\bm e_t\bm e_s^{\top}+\bm e_s\bm e_t^{\top}\right)\Bigr]
    = M_{st}+M_{ts}=2M_{ts},
\end{equation*}
valid for any symmetric $L\times L$ matrix $\bm M$.
Equation~\eqref{eq saddle condition C tilde} therefore gives
\begin{equation}
    C_{ts} = \frac{1}{N}\sum_{i=1}^{N}\frac{1}{\kappa_i} \Bigl[ \bm J_i^{-1}
    +\sigma_0^2\bm J_i^{-1}\bm w_i\bm w_i^{\top}\bm J_i^{-1} \Bigr]_{ts}.
    \label{eq saddle point equation C}
\end{equation}
For Eq.~\eqref{eq saddle condition C}, the dependence on $C_{ts}$
enters through $\bm V$ in Eq.~\eqref{eq def Vts} and hence
through $\bm J_i$, $\bm w_i$, and $z_i$. Differentiating the
definitions gives
\begin{align}
    \frac{\partial \bm V}{\partial C_{ts}}
    &= \frac{b_t b_s}{2\beta(1+\delta_{ts})}
    \left(\bm e_t\bm e_s^{\top}+\bm e_s\bm e_t^{\top}\right),
    \label{eq variation Vts}\\
    \frac{\partial \bm J_i}{\partial C_{ts}}
    &= -\bm B_i^{\top}\bm V^{-1} \frac{\partial \bm V}{\partial C_{ts}}\bm V^{-1}\bm B_i,\\
    \frac{\partial \bm w_i}{\partial C_{ts}}
    &= -\bm B_i^{\top}\bm V^{-1} \frac{\partial \bm V}{\partial C_{ts}}\bm V^{-1}\bm e_1.
\end{align}
The factor $1+\delta_{ts}$ in the denominator of
Eq.~\eqref{eq variation Vts} prevents double counting of a diagonal
entry when $t=s$. Substitution into Eq.~\eqref{eq def zi} gives
\begin{align}
    \frac{\partial z_i}{\partial C_{ts}}
    &= -\bm e_1^{\top}\bm V^{-1} \frac{\partial \bm V}{\partial C_{ts}}\bm V^{-1}\bm e_1
    -2\left(\frac{\partial \bm w_i}{\partial C_{ts}}\right)^{\top} \bm J_i^{-1}\bm w_i\notag\\
    &\quad +\bm w_i^{\top}\bm J_i^{-1}
    \frac{\partial \bm J_i}{\partial C_{ts}}\bm J_i^{-1}\bm w_i\notag\\
    &= -\Bigl(\bm e_1-\bm B_i\bm J_i^{-1}\bm w_i\Bigr)^{\top}
    \bm V^{-1}\frac{\partial \bm V}{\partial C_{ts}}\bm V^{-1}
    \Bigl(\bm e_1-\bm B_i\bm J_i^{-1}\bm w_i\Bigr).
\end{align}
For $i=1,\ldots,N$, define the $L$-dimensional vector
\begin{equation}
    \bm r_i = \bm e_1-\bm B_i\bm J_i^{-1}\bm w_i
\end{equation}
and introduce the $L\times L$ matrix
\begin{equation}
    \bm \Omega = \bm V^{-1} -\frac{1}{N}\sum_{i=1}^{N} \bm V^{-1} \Bigl(
    \bm B_i\bm J_i^{-1}\bm B_i^{\top} +\sigma_0^2\bm r_i\bm r_i^{\top} \Bigr) \bm V^{-1}.
    \label{eq def Omega}
\end{equation}
With this notation, the derivative takes the form
\begin{align}
    \frac{\partial \Phi_{\mathrm{RS}}}{\partial C_{ts}}
    &= \widetilde{C}_{ts} -\frac{1}{2}\operatorname{Tr}\left(
    \bm V^{-1}\frac{\partial \bm V}{\partial C_{ts}}\right)\notag\\
    &\quad -\frac{1}{2N}\sum_{i=1}^{N}\operatorname{Tr}\left(
    \bm J_i^{-1}\frac{\partial \bm J_i}{\partial C_{ts}}\right)
    -\frac{\sigma_0^2}{2N}\sum_{i=1}^{N} \frac{\partial z_i}{\partial C_{ts}}\notag\\
    &= \widetilde{C}_{ts} -\frac{1}{2}\operatorname{Tr}\left(
    \bm \Omega\frac{\partial \bm V}{\partial C_{ts}}\right)\notag\\
    &= \widetilde{C}_{ts} -\frac{b_t b_s}{2\beta(1+\delta_{ts})}\Omega_{ts}.
\end{align}
The last equality uses Eq.~\eqref{eq variation Vts} and the
symmetry of $\bm\Omega$. Equation~\eqref{eq saddle condition C}
then yields
\begin{equation}
    \widetilde{C}_{ts} = \frac{b_t b_s}{2\beta(1+\delta_{ts})}\Omega_{ts}.
    \label{eq saddle point equation C tilde}
\end{equation}

Equations~\eqref{eq saddle point equation C} and
\eqref{eq saddle point equation C tilde} are the RS saddle-point
equations. The symmetry assumed in Appendix~\ref{app:C3} applies
only to the replica index. We assume no additional structure in the time indices
beyond the symmetry $C_{ts}=C_{st}$ implied by the definition. For a given training set $\mathcal D$ and inverse
temperature $\beta$, we solve these $L(L+1)$ coupled equations
numerically for $C_{ts}^*$ and $\widetilde C_{ts}^*$. We then
substitute these values into the expression derived in
Appendix~\ref{app:C3} to evaluate the Bayes generalization loss
per degree of freedom $g(\mathcal D)$.
\par\bigskip
\endgroup
\twocolumngrid

\section{Optimal transport distances among the three distributions}
\label{sec appendix D}

We track numerically how closely the model distribution
$P_0(\bm x_0\mid\bm A(\tau))$ approaches both
the predictive distribution
$P_{\mathrm{pred}}(\bm x_0\mid\mathcal D)$ and the true distribution
$q(\bm x_0)$ during standard training. The training time $\tau$ is
distinct from the time index $t$ of the reverse process. We use the
same data set $\mathcal D$ for training and for computing the
predictive distribution. We fix the temperature $T=1/\beta$ of the
predictive distribution at the value $T_*$ that minimizes
$g_{\mathrm{excess}}(\mathcal D)$, defined in
Eq.~\eqref{eq def g excess main text} of Sec.~\ref{sec:results1}.

\subsection{Optimal transport distance}
\label{sec D Wasserstein distance}

Optimal transport asks how to redistribute probability mass from
one distribution $P$ to another $Q$ at the least total cost. For
distributions with finite second moments, the Wasserstein distance
of order two is
\begin{equation}
    W_2(P,Q)=
    \left(\min_{\pi\in\Pi(P,Q)}
    \int \|\bm x-\bm y\|_2^2\,d\pi(\bm x,\bm y)\right)^{1/2},
    \label{eq D Wasserstein}
\end{equation}
where $\Pi(P,Q)$ is the set of all joint distributions with marginals
$P$ and $Q$. The distance $W_2$ satisfies the metric axioms, including
the triangle inequality~\cite{Villani2009}. The calculations below use
the root mean square of the one-dimensional $W_2$ distances along
the projection directions specified in
Appendix~\ref{sec D three distances}. This quantity also satisfies
the triangle inequality, so the three pairwise distances can be
represented by the sides of a triangle.

\subsection{Sampling from the model distribution and the predictive distribution}
\label{sec D approximation of Bayes predictive}

Consider first how to sample from the model distribution for a
fixed parameter matrix $\bm A$. By Eq.~\eqref{eq Prev before HS} of
Appendix~\ref{app:C}, each step of the reverse process has the form
\begin{align}
    \bm x_{t-1}&=\bm F_t(\bm A)\bm x_t+\sqrt{1-\alpha_t}\,\bm z_t,
    \label{eq D reverse process}\\
    \bm F_t(\bm A)&=\frac{1}{\sqrt{\alpha_t}}\bm I-b_t\bm A,
    \qquad b_t=\frac{1-\alpha_t}{S_t\sqrt{\alpha_t}}.
    \label{eq D propagation}
\end{align}
The vectors $\bm x_L,\bm z_L,\ldots,\bm z_1$ are independent draws
from $\mathcal N(\bm 0,\bm I)$, and the same $\bm A$ applies at every
step.

Because Eq.~\eqref{eq D reverse process} is linear, $\bm x_t$ is
Gaussian with mean $\bm 0$ at every $t$. Denote its covariance by
$\bm\Sigma_t(\bm A)$. The noise $\bm z_t$ introduced at step $t$ is
independent of $\bm x_t$, so the covariance obeys the recursion
\begin{align}
    \bm\Sigma_L(\bm A)&=\bm I,\notag\\
    \bm\Sigma_{t-1}(\bm A)
    &=\bm F_t(\bm A)\bm\Sigma_t(\bm A)\bm F_t(\bm A)^\top\notag\\
    &\quad{}+(1-\alpha_t)\bm I.
    \label{eq D covariance recursion}
\end{align}
Iterating from $t=L$ down to $t=1$ determines the model distribution
\begin{equation}
    P_0(\bm x_0\mid\bm A)=\mathcal N\bigl(\bm 0,\bm\Sigma_0(\bm A)\bigr).
    \label{eq D conditional Gaussian}
\end{equation}
Given the Cholesky factorization
$\bm\Sigma_0(\bm A)=\bm L_{\bm A}\bm L_{\bm A}^{\top}$, a sample is
obtained by setting $\bm x_0=\bm L_{\bm A}\bm z$ for a standard
Gaussian vector $\bm z$. The covariance calculation accounts for
all $L$ steps of the reverse process. For a given $\bm A$, a single
factorization suffices to draw any number of samples. Their distribution
is exactly the same as if the reverse process were run afresh for each
sample.

The choice of $\bm A$ in Eq.~\eqref{eq D conditional Gaussian}
depends on the distribution of interest. Standard training follows
the evolution of $\bm A$ in time, whereas Bayesian prediction
requires its posterior distribution. Both calculations use the same
loss. Completing the square in $\bm A$ in
Eq.~\eqref{eq loss func like micro energy} of Appendix~\ref{app:A}
gives
\begin{align}
    \mathcal L(\bm A,\mathcal D)
    &=\mathrm{Tr}\bigl[(\bm A-\bm A^*)\bm K_{\mathcal D}
    (\bm A-\bm A^*)^\top\bigr]\notag\\
    &\quad{}+N-\gamma^2\mathrm{Tr}(\bm K_{\mathcal D}^{-1}),\notag\\
    \bm A^*&=\gamma\bm K_{\mathcal D}^{-1}.
    \label{eq D completion of square}
\end{align}
Since $k_2>0$ in Eq.~\eqref{eq def K D}, $\bm K_{\mathcal D}$ is
positive definite even when $p<N$. Thus $\bm A^*$ is the unique
minimizer of the training loss.

For standard training, consider the continuous-time limit of gradient
descent. Equation~\eqref{eq D completion of square} gives the gradient
flow
\begin{equation}
\begin{aligned}
    \frac{d\bm A(\tau)}{d\tau}
    &=-\left.\frac{\partial\mathcal L(\bm A,\mathcal D)}{\partial\bm A}
    \right|_{\bm A=\bm A(\tau)}\\
    &=-2\bigl(\bm A(\tau)-\bm A^*\bigr)\bm K_{\mathcal D}.
\end{aligned}
\label{eq D gradient flow}
\end{equation}
For an initial matrix $\bm A(0)$, the solution is
\begin{equation}
    \bm A(\tau)=\bm A^*+
    \bigl(\bm A(0)-\bm A^*\bigr)\exp(-2\tau\bm K_{\mathcal D}).
    \label{eq D learning trajectory}
\end{equation}
The entries of $\bm A(0)$ were drawn independently from
$\mathcal N(0,1/N)$. At each training time $\tau$, the matrix
$\bm A(\tau)$ along this single trajectory determined the covariance
of the model distribution. All eigenvalues of $\bm K_{\mathcal D}$
are positive, so $\bm A(\tau)\to\bm A^*$ as $\tau\to\infty$.

The predictive distribution is the posterior average of the
model distribution,
\begin{equation}
    P_{\mathrm{pred}}(\bm x_0\mid\mathcal D)=
    \int d\bm A\,P_0(\bm x_0\mid\bm A)P_{\mathrm{pos}}(\bm A\mid\mathcal D).
    \label{eq D predictive}
\end{equation}
With the posterior weight $e^{-N\beta\mathcal L(\bm A,\mathcal D)}$
of Appendix~\ref{app:B}, the terms in
Eq.~\eqref{eq D completion of square} that are independent of $\bm A$
cancel upon normalization. At $T>0$, the rows of $\bm A-\bm A^*$
are therefore independent Gaussian vectors with mean $\bm 0$ and
covariance $\frac{T}{2N}\bm K_{\mathcal D}^{-1}$. The limit $\bm A^*$
of standard training as $\tau\to\infty$ is also the posterior mean.

Let $\{\bm Z^{(m)}\}_{m=1}^M$ be independent $N\times N$ matrices with
independent standard Gaussian entries. The posterior samples at
$T_*$ were obtained as
\begin{equation}
    \bm A^{(m)}=\bm A^*+
    \sqrt{\frac{T_*}{2N}}\,\bm Z^{(m)}\bm K_{\mathcal D}^{-1/2},
    \quad m=1,\ldots,M.
    \label{eq D sample A}
\end{equation}
Replacing the posterior average in Eq.~\eqref{eq D predictive} by
the sample average gives
\begin{equation}
    P_{\mathrm{pred}}^{T_*}(\bm x_0\mid\mathcal D)
    \simeq\frac{1}{M}\sum_{m=1}^M
    \mathcal N\bigl(\bm 0,\bm\Sigma_0(\bm A^{(m)})\bigr).
    \label{eq D finite mixture}
\end{equation}
The approximation arises from evaluating the posterior average with
a finite sample of matrices. To sample from this mixture, choose $m$
uniformly from $1,\ldots,M$ and draw from the corresponding Gaussian.
The distance calculations in Appendix~\ref{sec D three distances}
use the projected marginals directly, without sampling $\bm x_0$.
When $T_*=0$, the zero-temperature limit of Eq.~\eqref{eq D sample A}
gives the predictive distribution $P_0(\bm x_0\mid\bm A^*)$, which
coincides with the model distribution in the long-time limit
of standard training.

\subsection{Calculation of the three projected distances}
\label{sec D three distances}

The three distributions are the model distribution
$P_0(\bm x_0\mid\bm A(\tau))$, the predictive distribution
$P_{\mathrm{pred}}^{T_*}(\bm x_0\mid\mathcal D)$, and the true
distribution $q(\bm x_0)=\mathcal N(\bm 0,\sigma_0^2\bm I)$.
For each training set $\mathcal D$, $T_*$ is the temperature that
minimizes $g_{\mathrm{excess}}(\mathcal D)$. Let $P$ and $Q$ denote
any two of these distributions.

To reduce the computational cost of optimal transport in high
dimensions, the calculation uses projections onto an orthonormal
eigenbasis $\bm\psi_1,\ldots,\bm\psi_N$ of $\bm K_{\mathcal D}$.
Since $\bm K_{\mathcal D}=k_1\hat{\bm C}_{\mathcal D}+k_2\bm I$,
this basis also diagonalizes the empirical covariance matrix
$\hat{\bm C}_{\mathcal D}$ of the training data. Within each
degenerate eigenspace, a single orthonormal basis was chosen.
For a given $\mathcal D$, we used the same basis for all three
distributions and all training times $\tau$.

For $\bm x\sim P$ and $\bm y\sim Q$, let $P_i$ and $Q_i$ denote the
one-dimensional marginal distributions of $\bm\psi_i^\top\bm x$ and
$\bm\psi_i^\top\bm y$, respectively. The projected distance between
$P$ and $Q$ is
\begin{equation}
    d(P,Q)=\left[\frac{1}{N}\sum_{i=1}^{N}W_2^2(P_i,Q_i)\right]^{1/2}.
    \label{eq D projected Wasserstein}
\end{equation}
In Fig.~\ref{fig:triangle dynamics} of the main text, each side of a
triangle has length $d$ as defined in Eq.~\eqref{eq D projected Wasserstein}.

An orthogonal change of coordinates leaves the $N$-dimensional
Wasserstein distance invariant. In Eq.~\eqref{eq D projected Wasserstein},
however, the transport cost is minimized independently in each
direction. Consequently,
\begin{equation}
    d(P,Q)\leq\frac{1}{\sqrt{N}}W_2(P,Q),
    \label{eq D projection inequality}
\end{equation}
and $d$ generally depends on the choice of basis. The triangle
inequality for the one-dimensional $W_2$ and Minkowski's inequality
together imply the triangle inequality for $d$. Even in the eigenbasis
of $\bm K_{\mathcal D}$, the covariance $\bm\Sigma_0(\bm A(\tau))$
of the model distribution is generally nondiagonal. Two
distributions can have identical marginals along every basis vector
and still differ in the correlations between directions. Thus
$d(P,Q)=0$ does not in general imply $P=Q$.

To evaluate Eq.~\eqref{eq D projected Wasserstein} for a fixed
$\bm A$, define the variance of the generated data along direction
$i$ by
\begin{equation}
    v_i(\bm A)=\bm\psi_i^\top\bm\Sigma_0(\bm A)\bm\psi_i.
    \label{eq D projected variance}
\end{equation}
By Appendix~\ref{sec D approximation of Bayes predictive}, the
model distribution and the true distribution have respective
marginals $\mathcal N(0,v_i(\bm A(\tau)))$ and
$\mathcal N(0,\sigma_0^2)$ in this direction. Hence
\begin{equation}
    d^2(P_0,q)=\frac{1}{N}\sum_{i=1}^{N}
    \left(\sqrt{v_i(\bm A(\tau))}-\sigma_0\right)^2.
    \label{eq D projected Gaussian distance}
\end{equation}

For $M$ independent draws $\bm A^{(1)},\ldots,\bm A^{(M)}$ from the
posterior at $T_*$, the marginal of Eq.~\eqref{eq D finite mixture}
along direction $i$ is
\begin{equation}
    \widehat P_{\mathrm{pred},i}^{T_*}
    =\frac{1}{M}\sum_{m=1}^{M}\mathcal N\!\left(0,v_i(\bm A^{(m)})\right).
    \label{eq D projected mixture}
\end{equation}
For the two sides involving the predictive distribution, let
$F_{P_i}$ and $F_{Q_i}$ be the cumulative distribution functions of
$P_i$ and $Q_i$, respectively. The distance between each Gaussian and
the mixture in Eq.~\eqref{eq D projected mixture} was computed by
numerical integration of the quantile formula~\cite{Peyre2019}
\begin{equation}
    W_2^2(P_i,Q_i)=\int_0^1
    \left[F_{P_i}^{-1}(u)-F_{Q_i}^{-1}(u)\right]^2\,du,
    \label{eq D quantile distance}
\end{equation}
where $F^{-1}$ denotes the quantile function. We evaluated the
cross term by integration by parts followed by 96-point
Gauss--Legendre quadrature. This quadrature applies only to the
one-dimensional integral. The average over eigenvectors includes
all $N$ directions. Each trial used the
same $M$ matrices at every training time. Thus the length of the
side connecting the predictive and true distributions is independent
of $\tau$.

The calculations for the triangles in the main text used $N=1024$,
$L=1000$, and $\sigma_0=2$. Training and generation shared the same
noise schedule. The noise variance $1-\alpha_t$ increased linearly
with $t$ from $10^{-4}$ to a final value chosen so that
$\bar\alpha_L=10^{-4}$. With the training data and $\bm A(0)$ held
fixed, we drew $M=8$ matrices from the posterior in each of $B=2$
independent trials. For a given side, let $D_b$ denote the squared distance in
trial $b$. The plotted distance $\overline d$ and its estimated
standard error are
\begin{equation}
\begin{aligned}
    \overline d&=\sqrt{\overline D},\qquad
    \overline D=\frac{1}{B}\sum_{b=1}^{B}D_b,\\
    \mathrm{SE}(\overline d)&\simeq\frac{1}{2\overline d}
    \sqrt{\frac{\sum_{b=1}^{B}(D_b-\overline D)^2}{B(B-1)}}.
\end{aligned}
\label{eq D reported distance}
\end{equation}
This standard error estimates the variability due to posterior
sampling alone. It excludes variation across training sets or
initial conditions. The distance in
Eq.~\eqref{eq D projected Gaussian distance} is independent of the
posterior draws, so this side has the same length in both trials.

\bibliography{references}
\end{document}